\documentclass[11pt]{article}

\usepackage{acl}

\usepackage{zref-savepos}
\makeatletter
\def\acl@outernumbers{%
  \ifnum\zposx{acl.ln.\the\c@linenumber}=0 %
    \ifnum\ifdim\pagegoal>300pt 1\else 0\fi=1
      \ifdim\pagetotal>\dimexpr\pagegoal+4pt\relax
        \if@firstcolumn\makeLineNumberRight\else\makeLineNumberLeft\fi
      \else
        \if@firstcolumn\makeLineNumberLeft\else\makeLineNumberRight\fi
      \fi
    \else
      \if@firstcolumn\makeLineNumberLeft\else\makeLineNumberRight\fi
    \fi
  \else
    \ifnum\zposx{acl.ln.\the\c@linenumber}<12451840 %
      \makeLineNumberLeft
    \else
      \makeLineNumberRight
    \fi
  \fi}

\usepackage{times}
\usepackage{latexsym}
\usepackage{booktabs}
\usepackage{tabularx}

\usepackage[T1]{fontenc}
\usepackage{comment}
\usepackage[utf8]{inputenc}
\usepackage{multirow}
\usepackage{subcaption} 
\usepackage{inconsolata}
\usepackage{graphicx}
\usepackage{pifont}
\newcommand{\cmark}{\ding{51}}
\newcommand{\xmark}{\ding{55}}
\newcommand{\trollex}[5]{%
  \begin{minipage}[t]{0.235\textwidth}
    \centering
    \includegraphics[width=\linewidth,height=3.2cm,keepaspectratio]{#1}\\[3pt]
    \raggedright\scriptsize
    \textbf{Text:} #2\\[1pt]
    \textbf{Target:} #3\\[1pt]
    \textbf{Mechanism:} #4\\[1pt]
    \textbf{Explanation:} #5
  \end{minipage}}
\usepackage[most]{tcolorbox}
\usepackage{xcolor}
\usepackage{tabularx}

\definecolor{lightgraybg}{RGB}{245, 247, 250}
\definecolor{accentbar}{RGB}{59, 130, 246} 

\newtcolorbox{miniprompt}[1][Prompt]{
  colback=lightgraybg,
  colframe=accentbar,
  boxrule=0pt,
  leftrule=3pt, 
  arc=0pt,
  outer arc=0pt,
  left=8pt, right=8pt, top=6pt, bottom=6pt,
  fontupper=\small\ttfamily, 
  title=\textcolor{accentbar}{\textbf{\sffamily #1}},
  detach title,
  before upper={\tcbtitle\par\vspace{4pt}},
  breakable
}

\title{When Labels Are Not Enough: Diagnosing Multimodal Pragmatic Understanding through Bengali Troll Memes} 

\author{Anik Mahmud Shanto \\
  Southeast University, Dhaka \\
  \texttt{anik.mahmudshanto@seu.edu.bd} \\}

\begin{document}
\maketitle

\begin{abstract}
Recognizing communicative components in multimodal content 
does not necessarily entail understanding their intended 
meaning. We investigate this distinction through Bengali 
troll memes, whose interpretation requires identifying the 
target of ridicule, recognizing the trolling mechanism, 
and relating both to textual and visual evidence. We 
introduce \textbf{BanTrollEx}, a diagnostic benchmark of 
1,200 Bengali troll memes annotated with target categories, 
trolling mechanisms, and human-written explanations. We 
evaluate ten open-weight vision--language models 
(2B--12B parameters) under four configurations that vary 
the supplied gold categories and required classification 
outputs, supported by 48,000 individual human ratings. 
Without gold-label assistance, the highest macro-F1 scores 
for target and mechanism identification are 0.392 and 
0.295, respectively. Joint conditioning increases the 
mean human rating from 2.97 to 3.26, yet no model achieves 
a mean rating of 4 out of 5. Mechanism conditioning yields 
larger average gains than target conditioning. Analysis 
of selected difficult examples reveals persistent 
category misapplication and unsupported contextual claims 
even when both gold categories are supplied. Furthermore, 
reference-based metrics exhibit discrepancies with human 
judgments. These findings highlight the limitations of 
categorical assistance in culturally situated multimodal 
pragmatic interpretation. We plan to release the dataset, 
evaluation code, and annotation tool.
\end{abstract}

\textcolor{red}{This paper contains visuals that may be sensitive to some users.}

\section{Introduction}
\label{sec:intro}

Understanding multimodal communication requires interpreting 
meaning beyond its literal expressions. This is particularly 
relevant to memes, where humour, irony, and implicit criticism 
often emerge from the interaction of textual, visual, and 
cultural cues 
\citep{desai-etal-2022-nice,hwang-shwartz-2023-memecap,
dipto-etal-2026-memecult}. Although recent studies investigate 
pragmatic interpretation and figurative meaning in 
vision--language models (VLMs) 
\citep{zhou-etal-2026-came,wang-etal-2026-memescope}, 
the extent to which structured communicative information 
facilitates the interpretation of individual memes remains 
underexplored.

Troll memes provide a setting for investigating this problem. 
Trolling involves communicative behaviour intended to provoke 
or elicit reactions from others 
\citep{hardaker-2010-trolling,buckels-etal-2014-trolls}. 
In memes, it may be expressed through direct ridicule, irony, 
comparisons, or provocative framing. Interpreting such content 
involves identifying \emph{who or what} is targeted, recognizing 
\emph{how} ridicule is conveyed, and explaining \emph{why} 
the multimodal content conveys that meaning. Recognizing ironic 
framing, for instance, does not establish which textual and 
visual cues create the irony or how it applies to the intended 
target. This distinction motivates our central research 
question: \textit{Can VLMs adequately explain the intended 
ridicule when its target category and trolling mechanism 
are explicitly provided?}

Existing troll meme benchmarks primarily address binary 
classification 
\citep{suryawanshi-etal-2020-dataset,
suryawanshi-chakravarthi-2021-findings}, 
while related work investigates harmful content, targeted 
entities, and underlying meme meaning 
\citep{pramanick-etal-2021-detecting,
sharma-etal-2022-disarm,hee-etal-2023-decoding}. 
Recent studies further examine metaphor, culturally situated 
humour, and pragmatic inference 
\citep{mia-etal-2025-banmime,
dipto-etal-2026-memecult,wang-etal-2026-memescope}. 
Complementing these efforts, we examine how access to 
target and mechanism categories relates to explanation 
quality in Bengali memes, where colloquial expressions, 
local references, and culturally specific visual conventions 
can complicate interpretation.

We introduce \textbf{BanTrollEx}, a diagnostic benchmark 
of 1,200 Bengali troll memes annotated with four target 
categories, four trolling mechanisms, and human-written 
explanations. We evaluate ten open-weight VLMs 
(2B--12B parameters) under four configurations: without 
gold-label assistance, with the gold target, with the gold 
mechanism, and with both. Since the configurations vary 
both the supplied information and required classification 
outputs, the comparisons are diagnostic rather than causal. 
We complement automatic evaluation with 48,000 individual 
human ratings of 16,000 generated explanations.

Without gold-label assistance, the highest macro-F1 scores 
for target and mechanism identification are 0.392 and 0.295, 
respectively. Joint conditioning increases the mean human 
rating from 2.97 to 3.26, yet no model achieves a mean 
rating of 4 out of 5. Analysis of selected difficult 
examples further reveals category misapplication, unsupported 
contextual claims, and neglect of textual evidence despite 
access to both gold categories. These findings highlight 
the distinction between categorical information and its 
appropriate application to individual memes.

Our contributions are threefold:
\begin{itemize}
    \item We introduce \textbf{BanTrollEx}, a Bengali 
    multimodal benchmark jointly annotating targets, 
    trolling mechanisms, and human-written explanations, 
    supporting both categorical recognition and pragmatic 
    interpretation.

    \item We systematically examine explanation quality 
    under individual and joint conditioning on target 
    and mechanism categories. Across ten VLMs, mechanism 
    conditioning yields larger average gains than target 
    conditioning, while joint conditioning leaves 
    substantial interpretation difficulties unresolved.

    \item We characterize residual interpretation 
    failures under gold-label conditioning and examine 
    the agreement between automatic evaluation metrics 
    and human judgments, supported by extensive human 
    evaluation.
\end{itemize}

We plan to release the dataset, annotation tool, and 
evaluation code to support further research on culturally 
situated multimodal pragmatic interpretation.

\section{Related Work}
\label{sec:related}

\paragraph{Multimodal pragmatics.}
Pragmatic interpretation extends beyond literal meaning 
to account for communicative intent in context. Recent 
benchmarks examine pragmatic phenomena in language models 
\citep{sravanthi-etal-2024-pub} and context-dependent 
interpretation in multimodal models 
\citep{luo-etal-2024-codis,kim-etal-2026-read}. 
Memes provide a challenging setting for such interpretation 
because their intended meaning often emerges from the 
interaction of textual, visual, and contextual cues. 
\citet{zhou-etal-2026-came} examine discrepancies between 
figurative language recognition and explanation quality. 
M-QUEST investigates semantic and pragmatic dimensions 
of meme toxicity through question answering 
\citep{de-giorgis-etal-2026-m-quest}, while MemeScope 
examines pragmatic representations through layer-wise 
probing and causal analysis 
\citep{wang-etal-2026-memescope}. Our study complements 
these approaches by examining interpretation failures 
that persist when annotated communicative categories 
are explicitly supplied to models.

\paragraph{Trolling and harmful meme understanding.}
Trolling involves communicative behaviour intended to 
provoke, deceive, or disrupt interactions 
\citep{hardaker-2010-trolling}. Early computational 
studies investigated trolling in textual discussions 
\citep{mihaylov-etal-2015-finding,mihaylov-nakov-2016-hunting}, 
while subsequent multimodal research primarily addressed 
troll meme classification in Dravidian languages 
\citep{suryawanshi-etal-2020-dataset,
suryawanshi-chakravarthi-2021-findings,
lohith-etal-2024-telugu,
chakravarthi-etal-2024-overview-shared}. Related work 
has examined hate speech, misogyny, and offensive 
content in memes \citep{kiela-etal-2020-hateful,
fersini-etal-2022-semeval,
suryawanshi-etal-2020-multimodal,
pramanick-etal-2021-momenta-multimodal}, including 
the identification of targeted entities 
\citep{pramanick-etal-2021-detecting,
sharma-etal-2022-disarm}. While these studies characterize 
harmful content and its targets, BanTrollEx additionally 
annotates the communicative mechanisms through which 
ridicule is conveyed.

\paragraph{Explanation-oriented meme benchmarks.}
Existing resources provide explanations of multimodal 
sarcasm \citep{desai-etal-2022-nice}, hateful memes 
\citep{hee-etal-2023-decoding}, visual semantic roles 
\citep{sharma-etal-2023-meme}, and intended meme meaning 
\citep{hwang-shwartz-2023-memecap}. 
\citet{lin-etal-2024-towards} further investigate 
explanation generation through multimodal debate. 
Bengali multimodal benchmarks predominantly address 
sentiment, commercial intent, hate speech, and abuse 
(Table~\ref{tab:bengali-datasets}), with hierarchical 
classification also explored for commercial content 
\citep{shanto2026tsfc}. BANMIME 
\citep{mia-etal-2025-banmime} extends misogyny detection 
with metaphor-related annotations and explanations, 
while MemeCULT-1K \citep{dipto-etal-2026-memecult} 
examines culturally situated humour through human-written 
explanations and supplementary cultural context. 
BanTrollEx complements these resources with joint 
annotations of ridicule targets, trolling mechanisms, 
and explanations.

\begin{table*}[t]
\centering
\small
\setlength{\tabcolsep}{4pt}
\resizebox{0.75\textwidth}{!}{%
\begin{tabular}{lrlccc}
\toprule
\textbf{Dataset} & \textbf{\#Memes} & \textbf{Phenomenon} &
\textbf{Tgt.} & \textbf{Mech.} & \textbf{Expl.} \\
\midrule
MemoSen \citep{hossain-etal-2022-memosen}
& 4,417 & Sentiment & \xmark & \xmark & \xmark \\
MD$C^3$ \citep{shanto2025mdc3}
& 5,007 & Commercial Intent & \xmark & \xmark & \xmark \\
MUTE \citep{hossain-etal-2022-mute}
& 4,158 & Hate & \xmark & \xmark & \xmark \\
BanglaAbuseMeme \citep{das-mukherjee-2023-banglaabusememe}
& 4,043 & Abuse & \cmark & \xmark & \xmark \\
BHM \citep{hossain-etal-2024-deciphering}
& 7,148 & Hate & \cmark & \xmark & \xmark \\
BanHateME \citep{mia-fahim-2025-banhateme}
& 3,819 & Hate & \cmark & \xmark & \xmark \\
BANMIME \citep{mia-etal-2025-banmime}
& 2,000 & Misogyny & \xmark & \xmark & \cmark \\
Bn-HIB \citep{ullah-etal-2026-bengali}
& 3,247 & Hate/Inflammatory & \xmark & \xmark & \xmark \\
MemeCULT-1K$^\dagger$ \citep{dipto-etal-2026-memecult}
& 335 & Humour/Culture & \xmark & \xmark & \cmark \\
\midrule
\textbf{BanTrollEx (Ours)}
& 1,200 & \textbf{Trolling} & \cmark & \cmark & \cmark \\
\bottomrule
\end{tabular}}
\caption{Comparison of Bengali multimodal datasets by 
their primary phenomenon and annotation dimensions. 
Tgt.: target category; Mech.: trolling-specific 
mechanism; Expl.: human-written explanation. 
$^\dagger$Bengali subset, excluding 54 supplementary 
regional-dialect memes.}
\label{tab:bengali-datasets}
\end{table*}

\paragraph{Label-conditioned explanations.}
Recent studies examine zero-shot VLM performance on 
harmful memes \citep{rizwan-etal-2025-exploring}, 
cross-cultural generalization 
\citep{wang-etal-2026-native}, and multilingual multitask 
meme understanding \citep{shahroor-etal-2026-memelens}. 
In explainable NLP, a distinction exists between 
explanations generated alongside predictions and those 
conditioned on ground-truth labels 
\citep{camburu-etal-2018-esnli,
rajani-etal-2019-explain,
wiegreffe-marasovic-2021-teach}. We examine this 
distinction through individual and joint conditioning 
on two annotated communicative components. Unlike 
free-form contextual assistance, the supplied target 
and mechanism categories constrain interpretation 
without explicitly resolving the meaning of individual 
memes. This protocol enables diagnostic evaluation 
of whether categorical information facilitates 
evidence-grounded explanations and which interpretation 
failures remain under joint conditioning.

\section{The BanTrollEx Dataset}
\label{sec:dataset}

\begin{figure*}[t]
    \centering
    \includegraphics[width=1.0\linewidth]{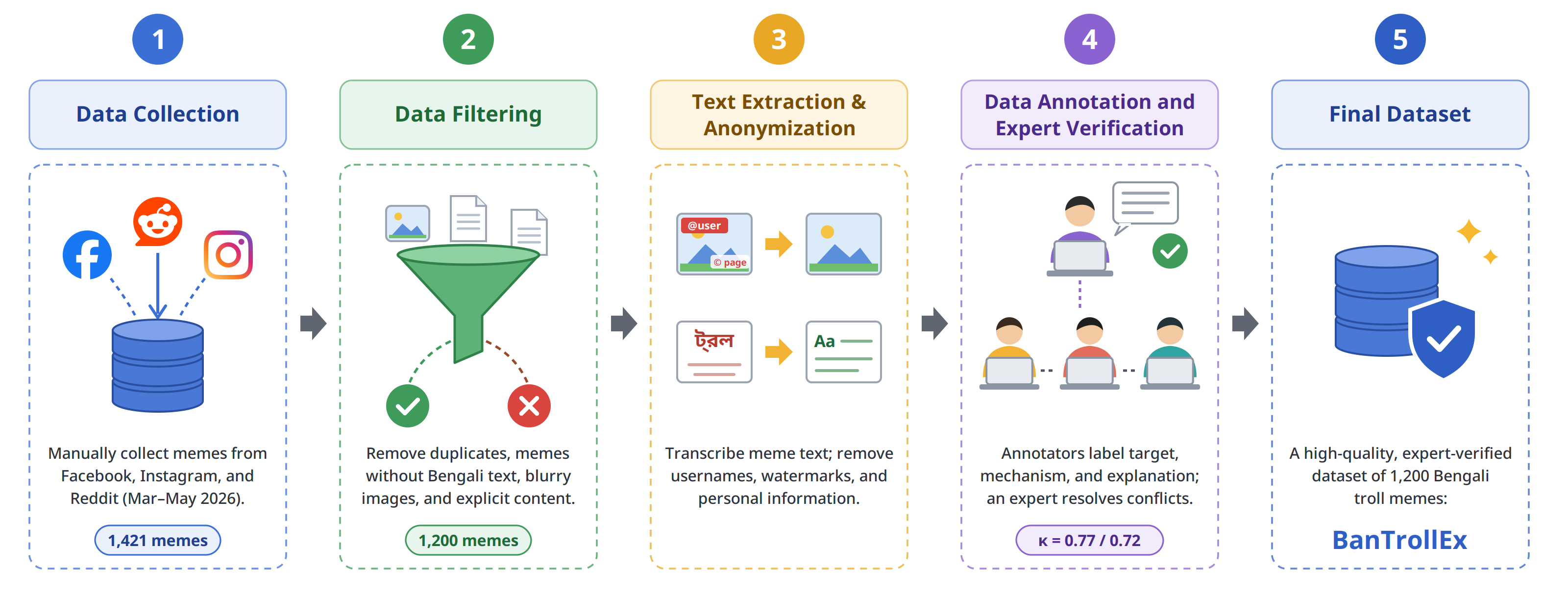}
    \caption{BanTrollEx construction pipeline, comprising 
    data collection, filtering, text transcription, 
    independent annotation, and expert verification.}
    \label{fig:dataset_dev}
\end{figure*}

BanTrollEx comprises 1,200 Bengali troll memes annotated with 
target categories, trolling mechanisms, and human-written 
explanations. The annotation scheme distinguishes categorical 
communicative information from its instance-specific 
interpretation, supporting diagnostic evaluation of multimodal 
pragmatic understanding. Figure~\ref{fig:dataset_dev} 
illustrates the dataset construction pipeline.

\subsection{Data Collection}
\label{sec:collection}

We manually collected 1,421 candidate Bengali memes from 
publicly accessible pages, groups, and communities on 
Facebook, Instagram, and Reddit between March and May 2026. 
Candidate memes were identified based on perceived trolling 
or humour rather than predefined keyword queries. The 
collection spans politics, sports, education, entertainment, 
social issues, and contemporary events. After filtering, 
the dataset comprises 673 memes from Facebook, 418 from 
Instagram, and 109 from Reddit. The collection reflects 
the sampled sources rather than the broader distribution 
of Bengali trolling.

\subsection{Data Filtering}
\label{sec:filtering}

We manually screened the collected memes to exclude 
(i) duplicate and near-duplicate memes, including repeated 
templates and re-uploads, (ii) memes without Bengali text, 
(iii) low-quality or incomplete memes whose textual or 
visual content could not be reliably interpreted, 
(iv) sexually or visually explicit material, and 
(v) humorous memes lacking an identifiable target of 
ridicule or provocation. These criteria yielded 1,200 
memes. Category-wise exclusion counts were not recorded.

To mitigate privacy risks, we removed identifying metadata, 
including usernames, profile information, and platform 
watermarks. We manually transcribed the embedded Bengali 
text to reduce transcription errors associated with 
stylized fonts, overlapping visual elements, and noisy 
backgrounds. Providing transcriptions alongside the images 
reduces the dependence of subsequent evaluation on OCR 
performance.

\subsection{Annotation Guidelines}
\label{sec:guidelines}

We distinguish two categorical dimensions of trolling: 
the target of ridicule and the communicative mechanism 
through which it is conveyed. A free-text explanation 
complements these annotations by accounting for their 
application to the meme's textual, visual, and contextual 
content. The annotation categories were developed 
iteratively by identifying recurring patterns in the 
collected memes and consolidating overlapping categories.

\paragraph{Target.}
The target specifies whom or what the meme primarily 
ridicules or provokes. We define three categories informed 
by prior harmful meme research 
\citep{pramanick-etal-2021-detecting,hossain-etal-2024-deciphering}: 
\emph{Individual}, referring to specific persons or 
characters; \emph{Organization}, referring to formally 
established institutions or entities; and \emph{Community}, 
referring to groups with shared identities, characteristics, 
or affiliations. We additionally introduce \emph{Concept} 
to accommodate targets outside these categories, including 
behaviours, ideas, policies, and events.

\paragraph{Trolling mechanism.}
The mechanism characterizes the communicative strategy 
through which ridicule or provocation is conveyed. Based 
on recurring patterns in the collected memes and informed 
by broader accounts of trolling 
\citep{hardaker-2010-trolling}, we define four categories:

\begin{itemize}
    \item \textbf{Direct Derision (DRD):} Explicit 
    mockery, insults, or disparagement of the target.

    \item \textbf{Comparative \& Stereotypical 
    Ridicule (CSR):} Ridicule conveyed through 
    unfavorable comparisons, analogies, or stereotypes.

    \item \textbf{Ironic \& Deceptive Framing (IDF):} 
    Indirect ridicule conveyed through irony, sarcasm, 
    parody, or misleading framing.

    \item \textbf{Provocative Baiting (PBT):} 
    Inflammatory or deliberately contentious content 
    intended to elicit reactions or provoke conflict.
\end{itemize}

These categories characterize dominant communicative 
strategies rather than mutually exclusive rhetorical 
devices.

\paragraph{Annotation decision rule.}
Annotators identify the primary target and dominant 
mechanism rather than every depicted entity or rhetorical 
device. The dominant mechanism is determined by its 
contribution to the intended ridicule, rather than the 
mere presence of particular textual or visual cues. 
Ambiguous cases are resolved through expert review. 
The resulting labels represent predominant, expert-reviewed 
interpretations, acknowledging that alternative readings 
may exist. Detailed category definitions and annotation 
guidelines are provided in Table~\ref{tab:guidelines-full} 
(Appendix~\ref{app:guidelines}).

\paragraph{Explanation.}
Annotators write explanations connecting the meme's 
textual and visual cues to its intended meaning, target, 
and trolling mechanism, incorporating relevant cultural, 
political, or social context where necessary. Following 
existing explanation-oriented meme resources 
\citep{hee-etal-2023-decoding,dipto-etal-2026-memecult}, 
explanations are written in English to facilitate 
comparison and reference-based evaluation. The task 
thus involves interpreting Bengali multimodal content 
and articulating its intended meaning in English.

\subsection{Annotation Process}
\label{sec:annotation}

\paragraph{Annotators and training.}
Three native Bengali-speaking undergraduate annotators 
(two male and one female), familiar with Bengali social 
media and meme culture, participated in the annotation 
process under the supervision of a professor with over 
ten years of research experience. Before the main 
annotation phase, the annotators completed a pilot 
exercise and received training on category definitions, 
annotation guidelines, and explanation requirements.

\paragraph{Label annotation and verification.}
Each meme was independently annotated by all three 
annotators for its target category and primary trolling 
mechanism. Initial labels were determined through 
majority voting. The supervising expert subsequently 
reviewed all assigned labels, including cases of 
annotator agreement, and resolved remaining conflicts 
and ambiguities.

\paragraph{Reference explanation construction.}
Each annotator independently wrote an English explanation 
for every meme. The supervising expert reviewed the meme, 
its finalized labels, and the three candidate explanations. 
An adequate candidate was selected and refined for 
correctness, completeness, and clarity; otherwise, the 
expert revised the available explanations or composed a 
new reference. External sources were consulted when 
necessary to verify cultural, political, or historical 
information. This process yielded one expert-verified 
reference explanation per meme.

\paragraph{Inter-annotator agreement.}
Before expert adjudication, Fleiss' $\kappa$ 
\citep{fleiss-1971-measuring} was 0.77 for target 
identification and 0.72 for mechanism identification, 
indicating substantial agreement 
\citep{landis-koch-1977-measurement}. The lower agreement 
for mechanisms suggests greater ambiguity in distinguishing 
communicative strategies, particularly when rhetorical 
devices overlap.

\paragraph{Annotator welfare.}
Annotators were informed of potentially offensive or 
sensitive content, permitted to take breaks, and compensated 
according to local standards. Further details are provided 
in the Ethical Considerations section.

\subsection{Dataset Statistics}
\label{sec:statistics}

\paragraph{Label distribution.}
Both annotation dimensions exhibit class imbalance. Among 
targets, Individual accounts for 56.6\% of instances, 
followed by Concept (21.3\%), Community (20.0\%), and 
Organization (2.1\%). Among mechanisms, Direct Derision 
accounts for 48.9\%, followed by Ironic \& Deceptive 
Framing (22.1\%), Comparative \& Stereotypical Ridicule 
(19.6\%), and Provocative Baiting (9.4\%). The normalized 
entropy is 0.76 for targets and 0.88 for mechanisms. 
Given this imbalance, we report macro-F1 and class-wise 
F1-scores for classification evaluation.

\paragraph{Target--mechanism association.}
We examine the statistical association between the two 
annotation dimensions to assess their informational 
overlap. A chi-square test indicates a significant 
association ($\chi^2(9)=206.3$, $p<10^{-38}$), with a 
bias-corrected Cram\'er's $V$ of 0.23. However, the 
directional uncertainty coefficients (Theil's $U$) 
remain low: $U(t\mid k)=0.09$ and $U(k\mid t)=0.07$, 
where $t$ and $k$ denote the target and mechanism 
categories, respectively. Thus, knowing one category 
reduces only a small proportion of the uncertainty 
associated with the other. This limited informational 
overlap motivates examining their individual and joint 
roles in explanation generation 
(\S\ref{sec:conditioning}).

\paragraph{Text and explanation length.}
The embedded Bengali text contains an average of 16.2 
words per meme, compared with 73.3 words for the English 
reference explanations. Explanation lengths also vary 
across target and mechanism categories. Further descriptive 
statistics and distributional analyses are provided in 
Appendix~\ref{app:stats} (Table~\ref{tab:stats} and 
Figure~\ref{fig:labels}).

\section{Experimental Setup}
\label{sec:setup}

\paragraph{Models.}
We evaluate ten open-weight VLMs spanning different
model families and parameter scales (2B--12B):
Qwen3.5-9B \citep{qwen3.5},
InternVL3.5-8B and InternVL3.5-4B
\citep{wang2025internvl35},
LLaMA-3-LLaVA-NeXT-8B \citep{li2024llavanextstrong},
Pixtral-12B \citep{agrawal2024pixtral},
Gemma3-4B \citep{gemmateam2025gemma3},
Qwen3VL-4B and Qwen3VL-2B \citep{bai2025qwen3vl},
PaliGemma2-3B \citep{steiner2024paligemma2},
and SmolVLM2-2.2B \citep{marafioti2025smolvlm}.
All models are evaluated zero-shot, without task-specific
fine-tuning or in-context demonstrations.

\paragraph{Implementation.}
Models receive the meme image and its manually
transcribed Bengali text. We use greedy decoding with
a repetition penalty of 1.05 and a maximum generation
length of 320 tokens. Reasoning modes are disabled
where applicable. Decoding parameters remain fixed
across models and conditioning configurations.
Further implementation details are provided in
Appendix~\ref{app:implementation}.

\paragraph{Evaluation.}
We evaluate target and mechanism identification using
macro-F1 and class-wise F1-scores. For explanation
generation, we report ROUGE-L, METEOR, BERTScore,
and SBERT similarity, supplemented by LLM-based
and human evaluation. We use Gemini 3 Flash as the
LLM judge, adapting the LAVE evaluation protocol
to explanation generation. Human evaluation covers
a fixed random sample of 400 memes across all ten
models and four configurations, yielding 16,000
evaluated explanations. Each explanation receives
three independent ratings from a pool of twelve
native Bengali-speaking evaluators blinded to model
and configuration identities. This yields 48,000
individual ratings, with a Krippendorff's $\alpha$
of 0.82. Both human and LLM-based evaluation use
a five-point rating scale. Detailed evaluation
procedures are provided in Appendix~\ref{app:evaluation}.

\section{Methodology}
\label{sec:method}

\subsection{Task Formulation}
\label{sec:tasks}

We formulate troll meme interpretation along three 
complementary dimensions: the target of ridicule, its 
communicative mechanism, and its intended meaning. 
Let $m=(I,T)$ denote a meme comprising an image $I$ 
and its manually transcribed Bengali text $T$. Given 
a known troll meme, we define three tasks:

\begin{itemize}
    \item \textbf{Target identification:} Predict the 
    primary target category 
    $t \in \{\textsc{ind}, \textsc{org}, 
    \textsc{com}, \textsc{con}\}$, corresponding to 
    Individual, Organization, Community, and Concept.

    \item \textbf{Mechanism identification:} Predict 
    the dominant trolling mechanism 
    $k \in \{\textsc{drd}, \textsc{csr}, 
    \textsc{idf}, \textsc{pbt}\}$, corresponding to 
    Direct Derision, Comparative \& Stereotypical 
    Ridicule, Ironic \& Deceptive Framing, and 
    Provocative Baiting.

    \item \textbf{Explanation generation:} Generate 
    an English explanation $e$ that accounts for 
    the intended ridicule or provocation by relating 
    textual and visual cues to the target, mechanism, 
    and relevant contextual knowledge.
\end{itemize}

While the first two tasks assess recognition of 
communicative components, explanation generation 
requires articulating how these components relate 
to the meme's intended meaning. We therefore treat 
explanation generation as the primary task.

\subsection{Diagnostic Conditioning}
\label{sec:conditioning}

To examine whether access to structured communicative 
information facilitates pragmatic interpretation, we 
evaluate four prompting configurations with varying 
access to gold target and mechanism labels:

\begin{itemize}
    \item \textbf{P0 (Unconditioned):} Predict both 
    the target and mechanism and generate an 
    explanation without gold-label information.

    \item \textbf{P1 (Target-conditioned):} Given 
    the gold target, predict the mechanism and 
    generate an explanation.

    \item \textbf{P2 (Mechanism-conditioned):} Given 
    the gold mechanism, predict the target and 
    generate an explanation.

    \item \textbf{P3 (Jointly conditioned):} Given 
    both gold labels, generate an explanation.
\end{itemize}

\begin{table}[t]
\centering
\small
\begin{tabular}{@{}lcccc@{}}
\toprule
& \multicolumn{2}{c}{\textbf{Provided}} &
\multicolumn{2}{c}{\textbf{Predicted}} \\
\cmidrule(lr){2-3}\cmidrule(l){4-5}
\textbf{Setting} & Target & Mech. & Labels & Expl. \\
\midrule
P0: Plain       & -- & -- & T, M & \cmark \\
P1: + Target    & \cmark & -- & M & \cmark \\
P2: + Mechanism & -- & \cmark & T & \cmark \\
P3: + Both      & \cmark & \cmark & -- & \cmark \\
\bottomrule
\end{tabular}
\caption{Diagnostic conditioning configurations.
T: target; M: mechanism; Expl.: explanation.
Supplied gold labels include their category names 
and definitions.}
\label{tab:settings}
\end{table}

As summarized in Table~\ref{tab:settings}, all 
configurations retain the same explanation instructions 
but omit prediction of the supplied categories. 
Comparisons against P0 characterize changes in 
explanation quality under individual and joint 
conditioning, while P3 additionally exposes 
interpretation failures that persist when both gold 
categories are available. The protocol also permits 
conditional evaluation of target identification 
(P0 vs.\ P2) and mechanism identification 
(P0 vs.\ P1).

Since the configurations vary both the supplied 
information and the required classification outputs, 
these comparisons are diagnostic rather than causal. 
Furthermore, gold categories constrain interpretation 
without explicitly identifying the targeted entity 
or the evidence underlying the ridicule. Prompt 
design details are provided in 
Appendix~\ref{app:prompts}.

\section{Results and Analysis}
\label{sec:results}

We first examine the recognition of communicative components 
and subsequently investigate whether access to these components 
facilitates pragmatic explanation. We further assess the 
agreement between automatic metrics and human judgments.

\subsection{Target and Mechanism Identification}
\label{sec:results-classification}

\begin{table}[t]
\centering
\small
\setlength{\tabcolsep}{4pt}
\begin{tabular}{lcccc}
\toprule
& \multicolumn{2}{c}{\textbf{Target}} &
\multicolumn{2}{c}{\textbf{Mechanism}} \\
\cmidrule(lr){2-3}\cmidrule(l){4-5}
\textbf{Model} & $P_0$ & $P_2$ & $P_0$ & $P_1$ \\
\midrule
Pixtral-12B       & 0.365 & \textbf{0.428} & 0.234 & 0.346 \\
Qwen3.5-9B        & \textbf{0.392} & 0.420 & \textbf{0.295} & \textbf{0.369} \\
InternVL3.5-8B    & 0.387 & 0.424 & 0.275 & 0.318 \\
LLaMA-3-LLaVA-NeXT-8B & 0.308 & 0.348 & 0.256 & 0.278 \\
\midrule
Qwen3VL-4B        & 0.239 & 0.314 & 0.098 & 0.257 \\
InternVL3.5-4B    & 0.203 & 0.247 & 0.082 & 0.193 \\
Gemma3-4B         & 0.177 & 0.225 & 0.074 & 0.160 \\
PaliGemma2-3B     & 0.157 & 0.207 & 0.066 & 0.130 \\
SmolVLM2-2.2B     & 0.125 & 0.188 & 0.056 & 0.099 \\
Qwen3VL-2B        & 0.225 & 0.270 & 0.090 & 0.222 \\
\bottomrule
\end{tabular}
\caption{Macro-F1 scores for target and mechanism 
identification under unconditioned ($P_0$) and conditioned 
($P_2$ for target; $P_1$ for mechanism) settings. Scores 
are computed from rounded class-wise F1 values in 
Table~\ref{tab:classwise_f1_results}. Best scores are 
in \textbf{bold}.}
\label{tab:classification_main}
\end{table}

\paragraph{Mechanism identification is more challenging 
than target identification.}
Under $P_0$, all ten VLMs achieve lower macro-F1 on 
mechanism identification than on target identification 
(Table~\ref{tab:classification_main}). Qwen3.5-9B leads 
both tasks, with macro-F1 scores of 0.392 and 0.295, 
respectively. Class-wise results reveal substantial 
variation, with Individual receiving the highest target 
F1-scores and Provocative Baiting consistently receiving 
the lowest mechanism F1-scores. The lower performance on 
mechanism identification is consistent with the greater 
annotation disagreement observed for this dimension, 
although differences in class distributions and category 
boundaries preclude attributing this disparity solely to 
interpretation difficulty.

\paragraph{Conditional recognition improves but remains 
limited.}
Providing the gold mechanism improves target macro-F1 
($P_2$ vs.\ $P_0$), while providing the gold target 
improves mechanism macro-F1 ($P_1$ vs.\ $P_0$) across 
all ten models. Nevertheless, the highest conditioned 
macro-F1 scores remain 0.428 and 0.369, respectively. 
Thus, access to one communicative category is useful for 
recognizing the other under the tested configurations, 
but does not resolve the substantial recognition errors. 
Detailed class-wise results and confusion matrices are 
provided in Appendix~\ref{app:classification}.

\begin{table*}[t]
\centering
\small
\setlength{\tabcolsep}{2.6pt}
\resizebox{\textwidth}{!}{%
\begin{tabular}{l cc cc cc cc cccc cccc}
\toprule
 & \multicolumn{2}{c}{\textbf{ROUGE-L}} 
 & \multicolumn{2}{c}{\textbf{METEOR}} 
 & \multicolumn{2}{c}{\textbf{BERTScore}} 
 & \multicolumn{2}{c}{\textbf{SBERT}} 
 & \multicolumn{4}{c}{\textbf{LLM Judge}} 
 & \multicolumn{4}{c}{\textbf{Human}} \\
\cmidrule(lr){2-3}\cmidrule(lr){4-5}
\cmidrule(lr){6-7}\cmidrule(lr){8-9}
\cmidrule(lr){10-13}\cmidrule(lr){14-17}
\textbf{Model} 
& P0 & P3 & P0 & P3 & P0 & P3 & P0 & P3 
& P0 & P1 & P2 & P3 & P0 & P1 & P2 & P3 \\
\midrule
Pixtral-12B 
& \textbf{0.210} & \textbf{0.234} 
& 0.240 & 0.279 & 0.165 & 0.215 & 0.631 & 0.659 
& 3.32 & 3.29 & 3.34 & 3.37 
& 3.38 & 3.23 & 3.31 & 3.43 \\

Qwen3.5-9B 
& 0.197 & 0.213 
& \textbf{0.271} & \textbf{0.308} 
& 0.110 & 0.160 & \textbf{0.701} & \textbf{0.722} 
& \textbf{3.41} & \textbf{3.62} & \textbf{3.55} & \textbf{3.64} 
& \textbf{3.45} & \textbf{3.56} & \textbf{3.58} & \textbf{3.67} \\

InternVL3.5-8B 
& 0.199 & 0.216 & 0.235 & 0.266 
& \textbf{0.231} & \textbf{0.252} & 0.650 & 0.685 
& 3.30 & 3.32 & 3.37 & 3.42 
& 3.37 & 3.36 & 3.33 & 3.40 \\

LLaMA-3-LLaVA-NeXT-8B 
& 0.186 & 0.204 & 0.241 & 0.276 
& 0.067 & 0.094 & 0.609 & 0.639 
& 3.39 & 3.37 & 3.41 & 3.45 
& 3.35 & 3.33 & 3.38 & 3.47 \\
\midrule
Qwen3VL-4B 
& 0.191 & 0.200 & 0.232 & 0.253 
& 0.101 & 0.108 & 0.681 & 0.691 
& 3.20 & 3.22 & 3.11 & 3.29 
& 3.25 & 3.18 & 3.24 & 3.36 \\

InternVL3.5-4B 
& 0.192 & 0.209 & 0.203 & 0.238 
& 0.210 & 0.232 & 0.657 & 0.660 
& 3.02 & 3.13 & 3.21 & 3.27 
& 3.17 & 3.21 & 3.25 & 3.49 \\

Gemma3-4B 
& 0.185 & 0.191 & 0.221 & 0.238 
& 0.103 & 0.107 & 0.621 & 0.634 
& 1.31 & 1.29 & 1.38 & 3.19 
& 1.63 & 1.71 & 1.87 & 3.01 \\

PaliGemma2-3B 
& 0.179 & 0.190 & 0.209 & 0.223 
& 0.099 & 0.110 & 0.601 & 0.615 
& 2.71 & 2.74 & 2.76 & 2.89 
& 2.68 & 2.79 & 2.81 & 2.87 \\

SmolVLM2-2.2B 
& 0.162 & 0.179 & 0.210 & 0.220 
& 0.101 & 0.109 & 0.587 & 0.590 
& 2.20 & 2.45 & 2.53 & 2.63 
& 2.25 & 2.48 & 2.74 & 2.81 \\

Qwen3VL-2B 
& 0.192 & 0.198 & 0.220 & 0.237 
& 0.101 & 0.109 & 0.641 & 0.648 
& 3.13 & 3.18 & 3.16 & 3.32 
& 3.19 & 3.05 & 3.11 & 3.12 \\
\midrule
\textit{Mean} 
& 0.189 & 0.203 & 0.228 & 0.254 
& 0.129 & 0.150 & 0.638 & 0.654 
& 2.90 & 2.96 & 2.98 & 3.25 
& 2.97 & 2.99 & 3.06 & 3.26 \\
\bottomrule
\end{tabular}}
\caption{Explanation quality across diagnostic conditioning 
configurations. Reference-based metrics are reported for 
$P_0$ and $P_3$, while LLM-judge and human ratings (1--5) 
are reported for all four configurations. Models are grouped 
by parameter count (8--12B and $\leq$4B). Best scores per 
column are in \textbf{bold}. Full reference-based results 
are provided in Table~\ref{tab:explanation_eval}.}
\label{tab:explanation_main}
\end{table*}

\subsection{Pragmatic Explanation}
\label{sec:results-expl}

Table~\ref{tab:explanation_main} reports explanation 
quality across the four diagnostic configurations. Human 
ratings are obtained on the same 400 memes across all 
model--setting combinations, with three independent ratings 
per explanation (Appendix~\ref{app:evaluation}).

\paragraph{Explanation quality remains limited under 
joint conditioning.}
Joint conditioning ($P_3$) improves all four reference-based 
metrics and LLM-judge ratings for every model compared with 
$P_0$ (one-sided sign test, $p=0.001$ for each metric). 
Human ratings improve for nine of ten models ($p=0.011$), 
with the mean increasing from 2.97 to 3.26. These tests 
summarize consistency across the evaluated models, although 
shared model families may limit the independence of 
observations. Despite these improvements, the highest 
mean human rating is 3.67 (Qwen3.5-9B), and no model 
reaches a mean rating of 4 (\emph{good}). Providing both 
gold categories therefore leaves substantial difficulties 
in interpreting the intended ridicule.

\paragraph{Mechanism conditioning yields larger gains than 
target conditioning.}
Relative to $P_0$, target conditioning ($P_1$) yields a 
mean human-rating improvement of 0.02, compared with 0.09 
under mechanism conditioning ($P_2$). Nine of ten models 
receive higher human ratings under $P_2$ than under $P_1$. 
One possible explanation is that the mechanism provides 
more direct guidance on how ridicule is conveyed, whereas 
the target category constrains whom or what it concerns. 
However, the small absolute gains and differences in 
required classification outputs limit stronger conclusions 
regarding the relative utility of the two components.

\paragraph{Joint conditioning exhibits a larger-than-additive 
gain.}
The mean improvement under $P_3$ (0.29) exceeds the sum 
of the individual conditioning gains (0.11), suggesting 
potential complementarity between target and mechanism 
information. However, this descriptive contrast has not 
been tested for statistical significance and does not 
establish a causal interaction, given differences in 
the required classification outputs.

\paragraph{Conditioning gains vary substantially across 
models.}
Under $P_0$, parameter count correlates positively with 
human ratings (Spearman $\rho=0.78$, $p=0.008$). Models 
with at most 4B parameters exhibit larger mean improvements 
under joint conditioning than those with 8--12B parameters 
(approximately 0.42 vs.\ 0.11), narrowing the performance 
gap from 0.69 to 0.38. This difference is partly driven by 
Gemma3-4B, whose rating increases from 1.63 to 3.01. 
Excluding Gemma3-4B reduces the mean improvement among 
the remaining smaller models to approximately 0.22. 
Moreover, InternVL3.5-4B surpasses its 8B counterpart under 
$P_3$ (3.49 vs.\ 3.40), whereas Qwen3VL-2B receives a 
lower rating than under $P_0$ (3.12 vs.\ 3.19). These 
results indicate heterogeneous responses to conditioning 
rather than a uniform relationship between parameter 
count and its effectiveness.

\subsection{Agreement with Human Judgments}
\label{sec:results-metric-agreement}

Across the 40 model--setting combinations, the LLM judge 
exhibits the strongest Spearman correlation with mean 
human ratings ($\rho=0.92$), followed by ROUGE-L (0.80), 
METEOR (0.79), SBERT (0.70), and BERTScore (0.41). 
These correlations characterize agreement at the 
configuration level rather than the reliability of 
individual explanation assessments.

Reference-based metrics also yield divergent model 
rankings: under $P_3$, Pixtral-12B leads in ROUGE-L, 
InternVL3.5-8B in BERTScore, and Qwen3.5-9B in METEOR 
and SBERT. In particular, Gemma3-4B and Qwen3VL-2B 
obtain comparable METEOR scores under $P_0$ 
(0.221 vs.\ 0.220), despite substantially different 
human ratings (1.63 vs.\ 3.19). Reference similarity 
alone therefore provides an incomplete account of 
pragmatic explanation quality. We examine the underlying 
interpretation failures qualitatively in 
Section~\ref{sec:analysis}.

\subsection{Error Analysis}
\label{sec:analysis}

We analyze explanation failures in Qwen3.5-9B and
Gemma3-4B, which achieve the highest and lowest mean
human ratings under $P_0$, respectively. For each of
$P_0$ and $P_3$, we select 100 memes on which Gemma3-4B
receives a mean human rating of at most 2. Within each
setting, the explanations generated by both models on
the same selected memes are independently annotated by
two annotators using eight non-exclusive error categories
(Appendix~\ref{app:errors}). Disagreements are resolved
through adjudication by the supervising expert responsible
for dataset annotation verification. Since samples are
selected separately for each setting, the error counts
characterize difficult cases rather than paired error
reductions or dataset-wide error frequencies.

\begin{table}[t]
\centering
\small
\setlength{\tabcolsep}{5pt}
\begin{tabular}{l rr rr}
\toprule
& \multicolumn{2}{c}{\textbf{Qwen3.5-9B}} &
\multicolumn{2}{c}{\textbf{Gemma3-4B}} \\
\cmidrule(lr){2-3} \cmidrule(lr){4-5}
\textbf{Error} & $P_0$ & $P_3$ & $P_0$ & $P_3$ \\
\midrule
TXT & 1  & 0  & 31 & 10 \\
LIT & 24 & 13 & 40 & 23 \\
TGT & 21 & 11 & 29 & 18 \\
MEC & 25 & 16 & 33 & 21 \\
HAL & 31 & 27 & 37 & 23 \\
CUL & 20 & 11 & 31 & 19 \\
BEN & 0  & 0  & 0  & 0  \\
PAR & 3  & 1  & 13 & 7  \\
\bottomrule
\end{tabular}
\caption{Error counts on separately selected sets of
100 difficult memes per conditioning setting, evaluated
for both models. TXT: ignored text; LIT: literal
interpretation; TGT: target error; MEC: mechanism error;
HAL: unsupported contextual claims; CUL: cultural
reference error; BEN: Bengali interpretation error;
PAR: label parroting. Error categories are non-exclusive.}
\label{tab:errors}
\end{table}

\paragraph{Correct categories do not ensure correct 
interpretation.}
Despite receiving both gold categories under $P_3$, 
Qwen3.5-9B exhibits 11 target and 16 mechanism errors, 
while Gemma3-4B exhibits 18 and 21, respectively 
(Table~\ref{tab:errors}). Literal interpretations also 
persist in both models. These errors illustrate that 
access to the target and mechanism categories does not 
ensure their appropriate application to individual memes.

\paragraph{Unsupported contextual inference persists.}
HAL is the most frequent error for Qwen3.5-9B in both 
selected samples, occurring in 31 explanations under 
$P_0$ and 27 under $P_3$. Under $P_3$, Gemma3-4B also 
exhibits 23 HAL errors. Figure~\ref{fig:qualitative}(a) 
illustrates unsupported interpretations under $P_0$: 
Qwen3.5-9B attributes financial motives to the Bengali 
community, whereas Gemma3-4B introduces an unsupported 
physical stereotype. Neither explanation adequately 
captures the intended visual analogy. The persistence 
of HAL and CUL errors under $P_3$ further illustrates 
the limitations of categorical information in resolving 
contextual meaning.

\paragraph{Models differ in their use of textual 
evidence.}
Within the selected $P_0$ sample, Gemma3-4B overlooks 
the supplied Bengali text in 31 explanations, compared 
with one for Qwen3.5-9B. Such errors also occur in 
10 Gemma3-4B explanations under $P_3$. These observations 
highlight difficulties in incorporating textual evidence 
even when transcription is explicitly provided. Although 
no BEN errors occur in the selected samples, 
Figure~\ref{fig:qualitative}(b) illustrates a Bengali 
mistranslation error in a separately inspected example.

\paragraph{Label incorporation does not ensure 
evidence-grounded interpretation.}
Under $P_3$, label parroting occurs in one Qwen3.5-9B 
and seven Gemma3-4B explanations, making it less frequent 
than most other annotated errors. However, the absence 
of label parroting does not establish that the supplied 
categories are correctly interpreted or grounded in the 
meme's textual and visual evidence.

Collectively, these errors show that difficulties in 
applying target and mechanism categories, integrating 
multimodal evidence, and interpreting contextual meaning 
persist even when category prediction is no longer required.

\section{Conclusion}
\label{sec:conclusion}

We introduced \textbf{BanTrollEx}, a diagnostic benchmark 
for investigating multimodal pragmatic understanding through 
Bengali troll memes. Our evaluation of ten VLMs reveals 
substantial difficulties in both communicative component 
recognition and explanation generation. Although joint 
conditioning increases the mean human rating from 2.97 
to 3.26, no model achieves a mean rating of 4 out of 5. 
Mechanism conditioning yields larger average gains than 
target conditioning, yet category misapplication, 
unsupported contextual inference, and neglect of textual 
evidence persist even when both gold categories are 
provided. Furthermore, discrepancies between reference-based 
metrics and human judgments highlight the limitations of 
similarity-based evaluation. These findings underscore the 
distinction between access to categorical information and 
its appropriate application in interpreting culturally 
situated multimodal communication.

\section*{Limitations}

BanTrollEx focuses on pragmatic interpretation in Bengali 
troll memes rather than trolling detection or multimodal 
pragmatics more broadly. The findings may not generalize 
to other languages, cultural settings, or communicative 
phenomena. Class imbalance limits category-specific 
conclusions, while the broad scope of the Concept category 
introduces heterogeneity in target interpretation. Despite 
independent annotation and expert adjudication, the 
single-label scheme and single reference explanation per 
meme cannot fully accommodate alternative interpretations.

Our evaluation is restricted to ten open-weight VLMs 
(2B--12B) under zero-shot prompting. Manually transcribed 
Bengali text reduces dependence on OCR but does not 
eliminate difficulties in textual interpretation. Some 
reference explanations incorporate externally verified 
contextual knowledge not explicitly provided to the models, 
making it difficult to distinguish gaps in contextual 
knowledge from failures to integrate available evidence. 
The conditioning configurations vary both the supplied 
categories and required classification outputs, precluding 
causal attribution of performance differences to label 
conditioning alone. Generated explanations characterize 
observable model behaviour rather than internal reasoning 
processes. Moreover, the separately selected difficult 
examples used in the error analysis do not establish 
dataset-wide error frequencies or paired reductions 
across configurations.

Human evaluation captures overall explanation quality 
rather than separately assessing factual correctness, 
multimodal grounding, and cultural understanding. 
Correlations between automatic metrics and human ratings 
are computed at the model--setting level and therefore 
do not establish instance-level evaluation reliability.

\section*{Ethical Considerations}

BanTrollEx comprises publicly accessible memes manually 
collected from Facebook, Instagram, and Reddit. The 
dataset may contain offensive language, stereotypes, 
and ridicule directed at individuals or communities; 
their inclusion does not imply endorsement. We removed 
usernames, profile metadata, and watermarks to mitigate 
privacy risks, although individuals depicted in the 
memes may remain identifiable. We plan to release the 
annotations under CC BY-NC-SA 4.0 and provide restricted 
research access to images through a data-use agreement, 
subject to applicable copyright and platform requirements.

All dataset annotators, human evaluators, and error 
annotators participated voluntarily, were informed of 
potentially offensive content, and could take breaks 
or withdraw. Participants received compensation 
according to local standards. Explicit content was 
excluded during data filtering, and annotation was 
conducted offline. Institutional ethics approval was 
not required under our institution's rules.

The annotations reflect expert-reviewed interpretations 
rather than objective judgments of communicative intent. 
Independent annotation and expert adjudication help 
mitigate individual annotation biases but cannot 
eliminate cultural or interpretive subjectivity. 
Furthermore, as observed in our error analysis, generated 
explanations may introduce unsupported contextual claims 
or reinforce stereotypes. BanTrollEx is intended for 
research on multimodal interpretation. Its annotations 
and model-generated explanations should not be treated 
as definitive judgments about individuals or communities 
or used for automated content moderation without further 
validation and human oversight.

\bibliography{custom}

\appendix

\section{Annotation Guidelines}
\label{app:guidelines}

Table~\ref{tab:guidelines-full} presents the operational 
definitions and typical indicators of the target and 
mechanism categories. Annotators assigned one primary 
target, one dominant trolling mechanism, and a free-text 
explanation to each meme.

\begin{table*}[t]
\centering
\small
\renewcommand{\arraystretch}{1.15}
\begin{tabularx}{\textwidth}{@{}p{2.8cm}p{5.2cm}X@{}}
\toprule
\textbf{Category} & \textbf{Definition} & 
\textbf{Typical indicators and examples} \\
\midrule
\multicolumn{3}{@{}l}{\emph{Target}} \\

Individual (IND) &
A specific real or fictional person subjected to 
ridicule or provocation. &
Politicians, celebrities, athletes, creators, private 
individuals, fictional characters. \\

Organization (ORG) &
A formally established or identifiable organization 
subjected to ridicule or provocation. &
Political parties, companies, universities, government 
agencies, media outlets, clubs, NGOs. \\

Community (COM) &
A group of people connected by a shared identity, 
attribute, affiliation, occupation, location, or 
social position. &
Religious groups, genders, nationalities, regional 
groups, political supporters, professions, social 
classes, fan groups. \\

Concept (CON) &
An abstract or non-person target outside the other 
three categories. &
Behaviours, beliefs, ideologies, policies, social 
practices, trends, events, products, places, and systems. \\

\midrule
\multicolumn{3}{@{}l}{\emph{Trolling mechanism}} \\

Direct Derision (DRD) &
Ridicule conveyed through explicit mockery, insults, 
humiliation, or disparagement. &
Name-calling, vulgar insults, explicit mockery, 
attacks on appearance, intelligence, ability, or failure. \\

Comparative \& Stereotypical Ridicule (CSR) &
Ridicule conveyed through unfavourable comparisons, 
analogies, stereotypes, or generalised representations. &
Comparisons with animals or objects, group stereotypes, 
before--after contrasts, humiliating reaction-image 
comparisons. \\

Ironic \& Deceptive Framing (IDF) &
Indirect ridicule conveyed through irony, sarcasm, 
parody, impersonation, or misleading framing. &
Ironic praise, fabricated quotations, distorted context, 
text--image contradictions, apparent praise used as 
criticism. \\

Provocative Baiting (PBT) &
Inflammatory, polarising, or contentious content intended 
to elicit reactions or provoke conflict. &
Flame bait, taboo references, deliberate antagonism, 
inflammatory questions, politically or socially 
polarising challenges. \\

\bottomrule
\end{tabularx}
\caption{Operational definitions and typical indicators 
of target and trolling-mechanism categories. The indicators 
are illustrative rather than sufficient conditions for 
category assignment.}
\label{tab:guidelines-full}
\end{table*}

\paragraph{Target assignment.}
Annotators identified whom or what the meme primarily 
ridiculed or provoked, rather than every entity mentioned 
or depicted. When multiple targets were present, they 
selected the target central to the intended ridicule.

\paragraph{Mechanism assignment.}
When multiple trolling mechanisms were present, annotators 
selected the strategy contributing most to the intended 
ridicule or provocation. Category assignment was based 
on the communicative function of the meme rather than 
the presence of individual textual or visual indicators. 
Secondary mechanisms could therefore occur without 
determining the final label.

\paragraph{Explanation annotation.}
Annotators were instructed to write an English explanation 
that describes the relevant textual and visual content, 
identifies the intended target, and explains how the 
communicative mechanism conveys ridicule or provocation. 
Relevant cultural, political, or social context was 
incorporated when necessary for interpretation.

\paragraph{Ambiguity resolution.}
All categorical annotations, including cases of unanimous 
agreement, underwent expert verification. The expert 
resolved conflicting or ambiguous interpretations and 
finalized the reference explanations. The resulting 
annotations represent predominant, expert-reviewed 
interpretations rather than the only valid readings.

\section{Dataset Samples}
\label{app:data_samples}

\begin{figure*}[t]
  \centering
  \trollex{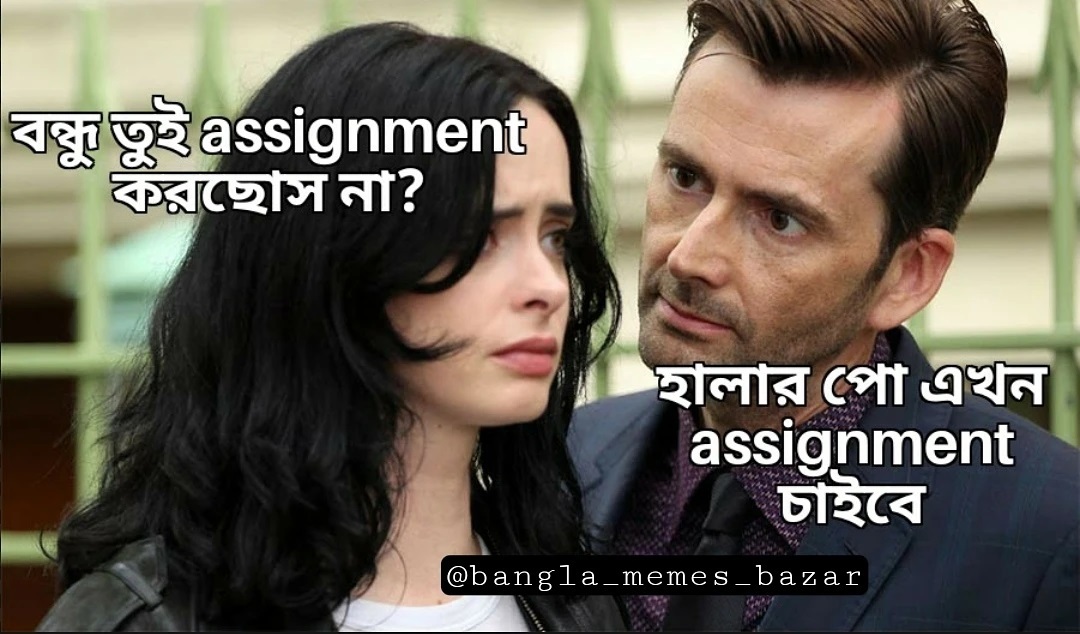}
          {Friend, you haven't done the assignment, have you? Son of a jerk will ask for the assignment now.}
          {Individual}%
          {Direct Derision}
          {The meme depicts an interaction about an unfinished assignment. The text uses an explicit insult to ridicule a person who is expected to ask for assignment answers without completing the work independently. Its trolling mechanism is direct derision because the criticism is expressed openly rather than through irony or indirect comparison.}\hfill
  \trollex{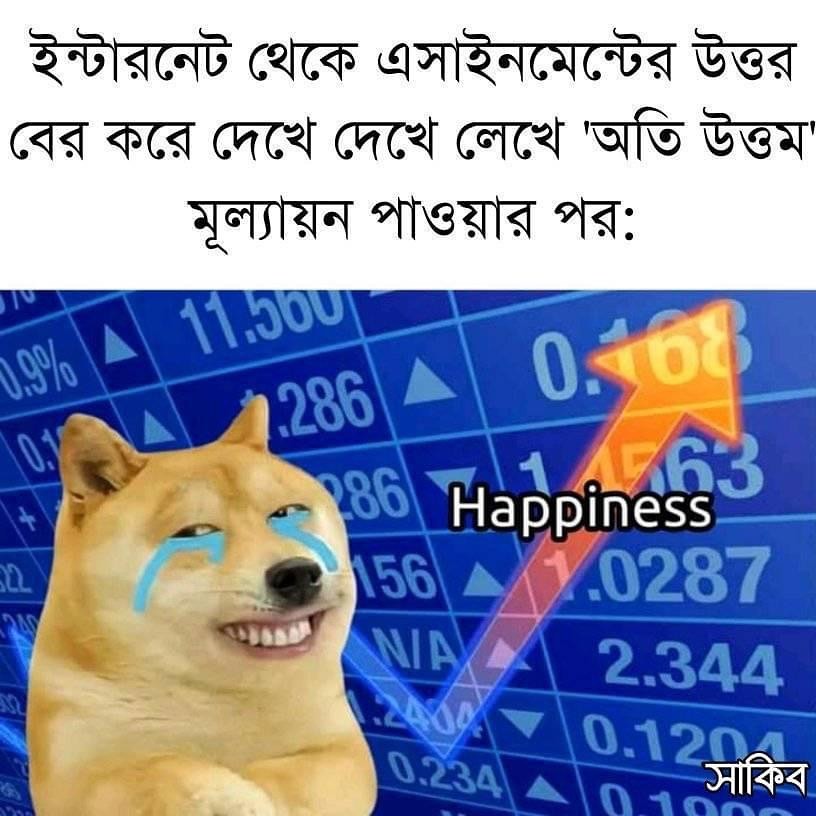}
          {After looking up and copying assignment answers from the internet and getting an 'Excellent' evaluation:\newline Happiness}
          {Concept}%
          {Ironic \& Deceptive Framing}
          {The meme depicts happiness after receiving an excellent evaluation for assignment answers copied from the internet. The positive evaluation contrasts with the lack of original effort, creating an ironic situation. It indirectly mocks the practice of receiving academic recognition for copied work.}\hfill
  \trollex{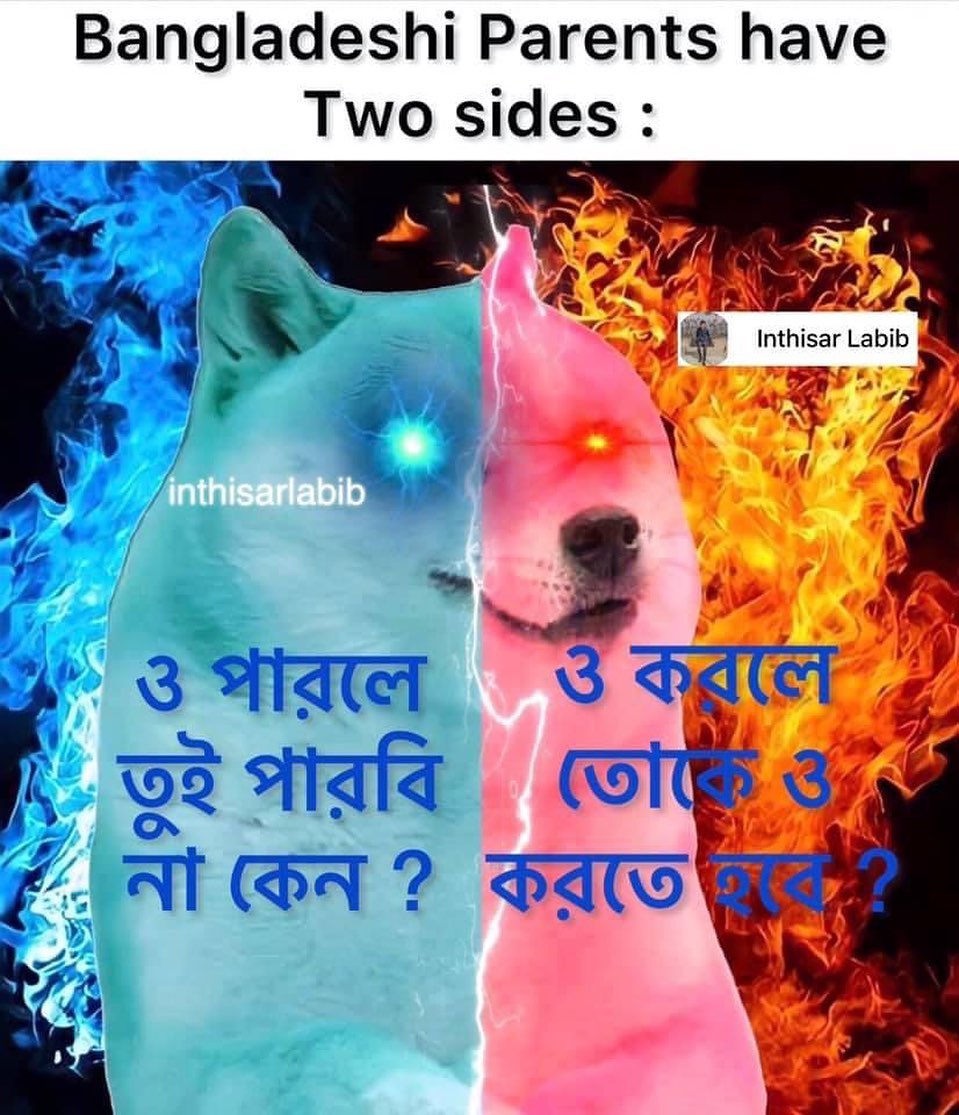}
          {Bangladeshi Parents have\newline Two sides:\newline Oh, if you're capable, why aren't you in a public university?\newline Oh, if you're capable, (do you also have to do this?)}
          {Community}%
          {Comparative \& Stereotypical Ridicule}
          {The meme contrasts two reactions attributed to Bangladeshi parents, using a split image to emphasize their conflicting expectations. It stereotypes parents as responding critically to different choices made by their children. The exaggeration ridicules this perceived inconsistency through comparison.}\hfill
  \trollex{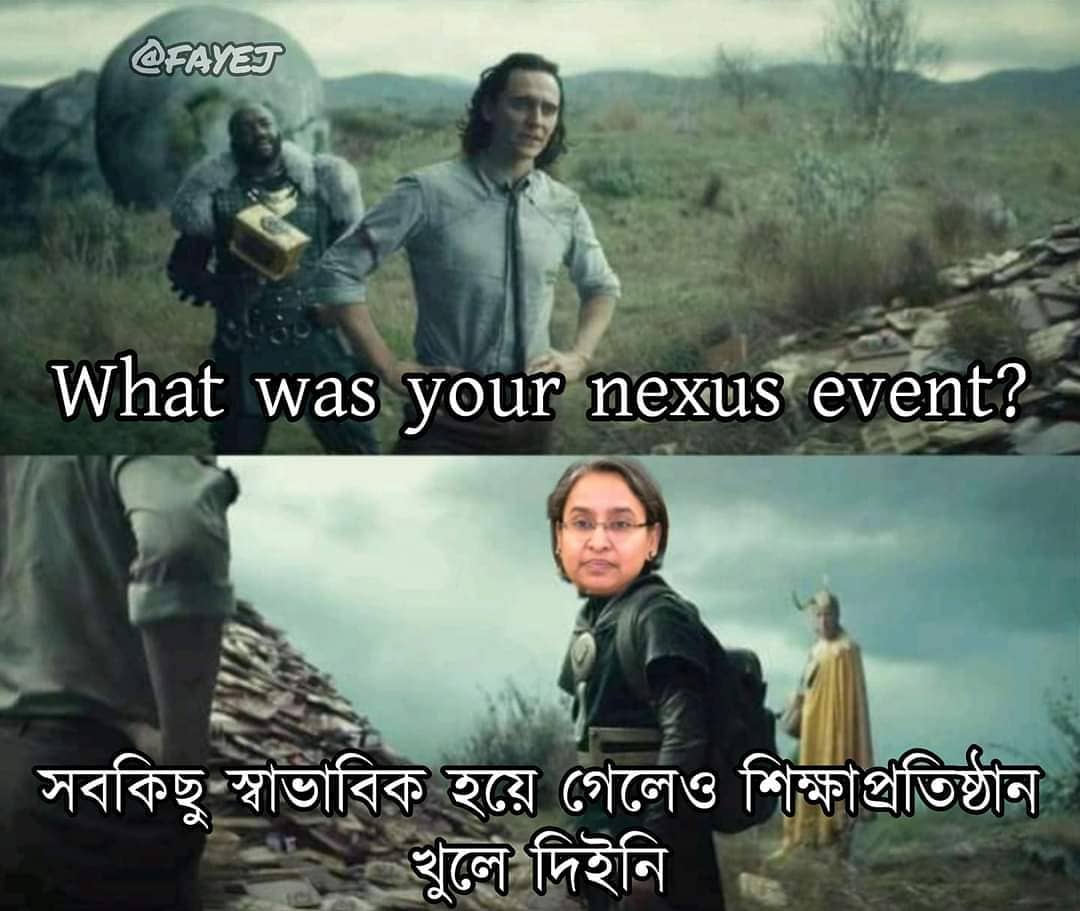}
          {What was your nexus event?\newline Even after everything returns to normal, reopen educational institutions.}
          {Organization}%
          {Provocative Baiting}
          {The meme mocks the educational institutions for post-COVID scenario. The visual reference to a well-known scene combined with the text humorously suggests a frustration with the schools being closed, despite other areas returning to normalcy. By juxtaposing a serious dialogue with the absurdity of educational institutions remaining closed, it provokes reactions from viewers regarding the ongoing situation in education.}

  \caption{Illustrative examples from BanTrollEx covering 
  all four target and trolling-mechanism categories. Each 
  example contains the original meme, its English-translated 
  text, categorical annotations, and human-written reference 
  explanation. Examples are selected for category coverage 
  rather than distributional representativeness.}
  \label{fig:examples}
\end{figure*}

Figure~\ref{fig:examples} presents four representative 
examples illustrating the annotation scheme of BanTrollEx. 
While the categorical annotations specify the target type 
and dominant trolling mechanism, the reference explanations 
describe how these categories apply to the textual, visual, 
and contextual content of each meme.

\section{Evaluation Metrics}
\label{app:evaluation}

\paragraph{Classification.}
We report macro-F1 and class-wise F1-scores for target 
and mechanism identification to account for class 
imbalance. Outputs that could not be resolved by the 
automatic parser were manually inspected and assigned 
a category only when the intended label was unambiguous.

\paragraph{Reference-based evaluation.}
We evaluate generated explanations against human-written 
references using ROUGE-L \citep{lin-2004-rouge}, 
METEOR \citep{banerjee-lavie-2005-meteor}, 
BERTScore \citep{zhang-etal-2020-bertscore}, and 
Sentence-BERT (SBERT) similarity 
\citep{reimers-gurevych-2019-sentence}. BERTScore is 
computed using RoBERTa-large 
\citep{liu-etal-2019-roberta} with baseline rescaling, 
while SBERT measures cosine similarity between 
\texttt{all-mpnet-base-v2} embeddings 
\citep{song-etal-2020-mpnet}. These metrics capture 
complementary aspects of lexical and semantic similarity 
but do not directly assess multimodal grounding or 
contextual correctness. Empty or unparseable explanations 
receive a score of zero. Scores are averaged over all 
1,200 memes.

\paragraph{LLM-based evaluation.}
Inspired by LAVE \citep{manas-etal-2024-improving} and 
LLM-as-a-judge approaches 
\citep{zheng-etal-2023-judging}, we employ Gemini 3 Flash 
to evaluate generated explanations. The judge receives 
the meme image, its manually transcribed Bengali text, 
the human-written reference explanation, and the 
model-generated explanation. It assigns an overall score 
based on factual consistency, explanation correctness, 
and fluency using a five-point scale: 
1 (\emph{very poor}), 2 (\emph{poor}), 
3 (\emph{acceptable}), 4 (\emph{good}), and 
5 (\emph{excellent}). These criteria inform a single 
holistic rating rather than separate dimension-specific 
scores. The evaluation prompt is provided in 
Appendix~\ref{app:prompts}.

\paragraph{Human evaluation.}
Twelve native Bengali-speaking undergraduate and graduate 
computer science students assessed generated explanations 
using the same five-point rating scale. Each evaluator 
received the meme image, its manually transcribed Bengali 
text, the human-written reference explanation, and the 
model-generated explanation. Evaluators considered visual 
and linguistic consistency, factual appropriateness, and 
the correctness of the interpretation of the meme's 
intended meaning and trolling mechanism.

We randomly sampled 400 memes and retained the same 
subset across all ten models and four conditioning 
configurations, yielding 16,000 explanations. Evaluators 
were divided into four groups of three, each assigned 
100 memes, and were blinded to model and configuration 
identities. Each explanation received three independent 
ratings, yielding 48,000 individual assessments. For 
each model--configuration combination, we averaged the 
three ratings per explanation and subsequently averaged 
the resulting scores across the 400 memes. Inter-rater 
agreement, measured using Krippendorff's $\alpha$, 
was 0.82.

\section{Full Explanation Results}
\label{app:full-results}

\begin{table}[t]
\centering
\scriptsize
\setlength{\tabcolsep}{3pt}
\begin{tabular}{@{}llcccc@{}}
\toprule
\textbf{Model} & \textbf{Setting} & \textbf{R-L} &
\textbf{METEOR} & \textbf{BScore} & \textbf{SBERT} \\
\midrule
\multirow{4}{*}{Qwen3.5-9B}
 & $P_0$ & 0.1973 & 0.2712 & 0.1104 & 0.7009 \\
 & $P_1$ & 0.2071 & 0.2799 & 0.1086 & 0.7047 \\
 & $P_2$ & 0.2101 & 0.2924 & 0.1371 & 0.7200 \\
 & $P_3$ & 0.2127 & \textbf{0.3078} & 0.1598 & \textbf{0.7224} \\
\midrule
\multirow{4}{*}{Pixtral-12B}
 & $P_0$ & 0.2097 & 0.2401 & 0.1649 & 0.6312 \\
 & $P_1$ & 0.2119 & 0.2452 & 0.1674 & 0.6321 \\
 & $P_2$ & 0.2160 & 0.2414 & 0.1798 & 0.6329 \\
 & $P_3$ & \textbf{0.2342} & 0.2787 & 0.2149 & 0.6594 \\
\midrule
\multirow{4}{*}{InternVL3.5-8B}
 & $P_0$ & 0.1993 & 0.2354 & 0.2307 & 0.6501 \\
 & $P_1$ & 0.2092 & 0.2434 & 0.2304 & 0.6627 \\
 & $P_2$ & 0.2104 & 0.2461 & 0.2506 & 0.6742 \\
 & $P_3$ & 0.2160 & 0.2660 & \textbf{0.2517} & 0.6850 \\
\midrule
\multirow{4}{*}{\shortstack[l]{LLaMA-3-\\LLaVA-NeXT-8B}}
 & $P_0$ & 0.1864 & 0.2409 & 0.0671 & 0.6090 \\
 & $P_1$ & 0.1871 & 0.2412 & 0.0451 & 0.6151 \\
 & $P_2$ & 0.1951 & 0.2518 & 0.0885 & 0.6312 \\
 & $P_3$ & 0.2037 & 0.2759 & 0.0940 & 0.6391 \\
\midrule
\multirow{4}{*}{Qwen3VL-4B}
 & $P_0$ & 0.1906 & 0.2317 & 0.1012 & 0.6812 \\
 & $P_1$ & 0.1927 & 0.2346 & 0.1015 & 0.6867 \\
 & $P_2$ & 0.1978 & 0.2463 & 0.1041 & 0.6853 \\
 & $P_3$ & 0.2003 & 0.2534 & 0.1081 & 0.6912 \\
\midrule
\multirow{4}{*}{Qwen3VL-2B}
 & $P_0$ & 0.1921 & 0.2200 & 0.1006 & 0.6412 \\
 & $P_1$ & 0.1943 & 0.2319 & 0.1002 & 0.6423 \\
 & $P_2$ & 0.1929 & 0.2212 & 0.1043 & 0.6430 \\
 & $P_3$ & 0.1976 & 0.2371 & 0.1087 & 0.6479 \\
\midrule
\multirow{4}{*}{InternVL3.5-4B}
 & $P_0$ & 0.1921 & 0.2028 & 0.2101 & 0.6571 \\
 & $P_1$ & 0.1987 & 0.2167 & 0.2140 & 0.6454 \\
 & $P_2$ & 0.2007 & 0.2041 & 0.2157 & 0.6402 \\
 & $P_3$ & 0.2089 & 0.2379 & 0.2324 & 0.6597 \\
\midrule
\multirow{4}{*}{Gemma3-4B}
 & $P_0$ & 0.1851 & 0.2213 & 0.1034 & 0.6210 \\
 & $P_1$ & 0.1873 & 0.2237 & 0.1039 & 0.6175 \\
 & $P_2$ & 0.1723 & 0.2356 & 0.1032 & 0.6229 \\
 & $P_3$ & 0.1912 & 0.2378 & 0.1067 & 0.6339 \\
\midrule
\multirow{4}{*}{PaliGemma2-3B}
 & $P_0$ & 0.1794 & 0.2091 & 0.0987 & 0.6011 \\
 & $P_1$ & 0.1821 & 0.2127 & 0.1053 & 0.6074 \\
 & $P_2$ & 0.1817 & 0.2158 & 0.1076 & 0.6069 \\
 & $P_3$ & 0.1897 & 0.2231 & 0.1102 & 0.6149 \\
\midrule
\multirow{4}{*}{SmolVLM2-2.2B}
 & $P_0$ & 0.1620 & 0.2097 & 0.1013 & 0.5870 \\
 & $P_1$ & 0.1638 & 0.2111 & 0.0917 & 0.5812 \\
 & $P_2$ & 0.1701 & 0.2178 & 0.1002 & 0.5873 \\
 & $P_3$ & 0.1792 & 0.2204 & 0.1089 & 0.5901 \\
\bottomrule
\end{tabular}
\caption{Full reference-based evaluation results across
the four conditioning settings. R-L: ROUGE-L;
BScore: baseline-rescaled BERTScore; SBERT: cosine
similarity between sentence embeddings. The highest
score for each metric across models and settings is
in \textbf{bold}.}
\label{tab:explanation_eval}
\end{table}

Table~\ref{tab:explanation_eval} reports the complete 
reference-based evaluation results across all models 
and conditioning configurations. Consistent with the 
main results (\S\ref{sec:results-expl}), joint 
conditioning ($P_3$) improves all four metrics relative 
to $P_0$ for every model.

Individual conditioning, however, does not consistently 
improve reference similarity. For instance, target 
conditioning reduces BERTScore for 
LLaMA-3-LLaVA-NeXT-8B from 0.0671 to 0.0451, 
while mechanism conditioning reduces ROUGE-L for 
Gemma3-4B from 0.1851 to 0.1723. InternVL3.5-4B 
also exhibits lower SBERT similarity under both 
individual conditioning configurations than under 
$P_0$ (0.6454 and 0.6402 vs.\ 0.6571). These 
variations indicate that access to a single 
communicative category does not uniformly improve 
similarity to the reference explanation.

Although joint conditioning consistently improves 
reference-based scores, the gains do not necessarily 
correspond to improvements in human-assessed 
explanation quality 
(\S\ref{sec:results-metric-agreement}).

\section{Dataset Statistics}
\label{app:stats}

\begin{table}[t]
\centering
\small
\setlength{\tabcolsep}{3pt}
\renewcommand{\arraystretch}{1.05}
\begin{tabularx}{\columnwidth}{@{}Xr@{}}
\toprule
\textbf{Statistic} & \textbf{Value} \\
\midrule
Total memes & 1,200 \\
\midrule
\multicolumn{2}{@{}l}{\emph{Target}} \\
\quad Individual & 679 (56.6\%) \\
\quad Concept & 256 (21.3\%) \\
\quad Community & 240 (20.0\%) \\
\quad Organization & 25 (2.1\%) \\
\midrule
\multicolumn{2}{@{}l}{\emph{Trolling mechanism}} \\
\quad Direct Derision & 587 (48.9\%) \\
\quad Ironic \& Deceptive Framing & 265 (22.1\%) \\
\quad Comparative \& Stereotypical Ridicule & 235 (19.6\%) \\
\quad Provocative Baiting & 113 (9.4\%) \\
\midrule
\multicolumn{2}{@{}l}{\emph{Bengali meme text}} \\
\quad Avg.\ length (words) & 16.2 $\pm$ 8.5 \\
\quad Avg.\ length (characters) & 80.2 $\pm$ 39.8 \\
\quad Vocabulary size & 7,155 \\
\midrule
\multicolumn{2}{@{}l}{\emph{English reference explanation}} \\
\quad Avg.\ length (words) & 73.3 $\pm$ 9.0 \\
\quad Avg.\ length (characters) & 445.6 $\pm$ 55.7 \\
\quad Vocabulary size & 6,001 \\
\bottomrule
\end{tabularx}
\caption{Descriptive statistics of BanTrollEx. Text and
explanation lengths are reported as mean $\pm$ standard
deviation.}
\label{tab:stats}
\end{table}

\begin{figure}[t]
    \centering
    \includegraphics[width=1.0\linewidth]{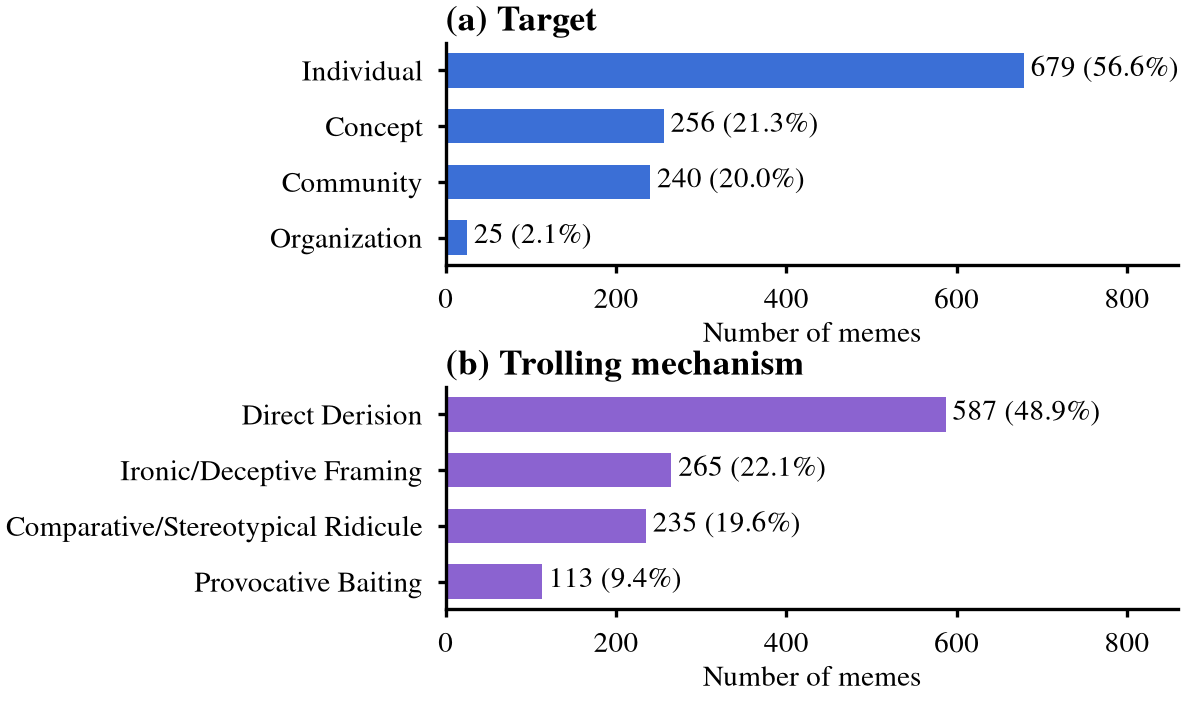}
    \caption{Distribution of target and trolling-mechanism 
    categories in BanTrollEx.}
    \label{fig:labels}
\end{figure}

\paragraph{Text and explanation characteristics.}
Table~\ref{tab:stats} summarizes the dataset characteristics, 
and Figure~\ref{fig:labels} illustrates the categorical 
distributions. The transcribed Bengali text contains an 
average of 16.2 words (range: 1--82), compared with 73.3 
words (range: 41--105) in the English reference 
explanations. The vocabulary comprises 7,155 and 6,001 
unique word types, respectively.

\paragraph{Category-wise variation.}
Kruskal--Wallis tests indicate significant differences 
in explanation length across trolling mechanisms 
($H=201.9$, $p<10^{-42}$) and target categories 
($H=75.6$, $p<10^{-15}$). Meme text length also varies 
across target categories ($H=15.5$, $p=0.001$). These 
differences characterize variation in text and explanation 
length across annotation categories but do not necessarily 
reflect differences in interpretation complexity.

\section{Qualitative Examples}
\label{app:qualitative}

\begin{figure*}[t]
  \centering\scriptsize
  \begin{minipage}[t]{0.20\textwidth}
    \vspace{0pt}\centering
    \includegraphics[width=\linewidth,height=3.4cm,keepaspectratio]{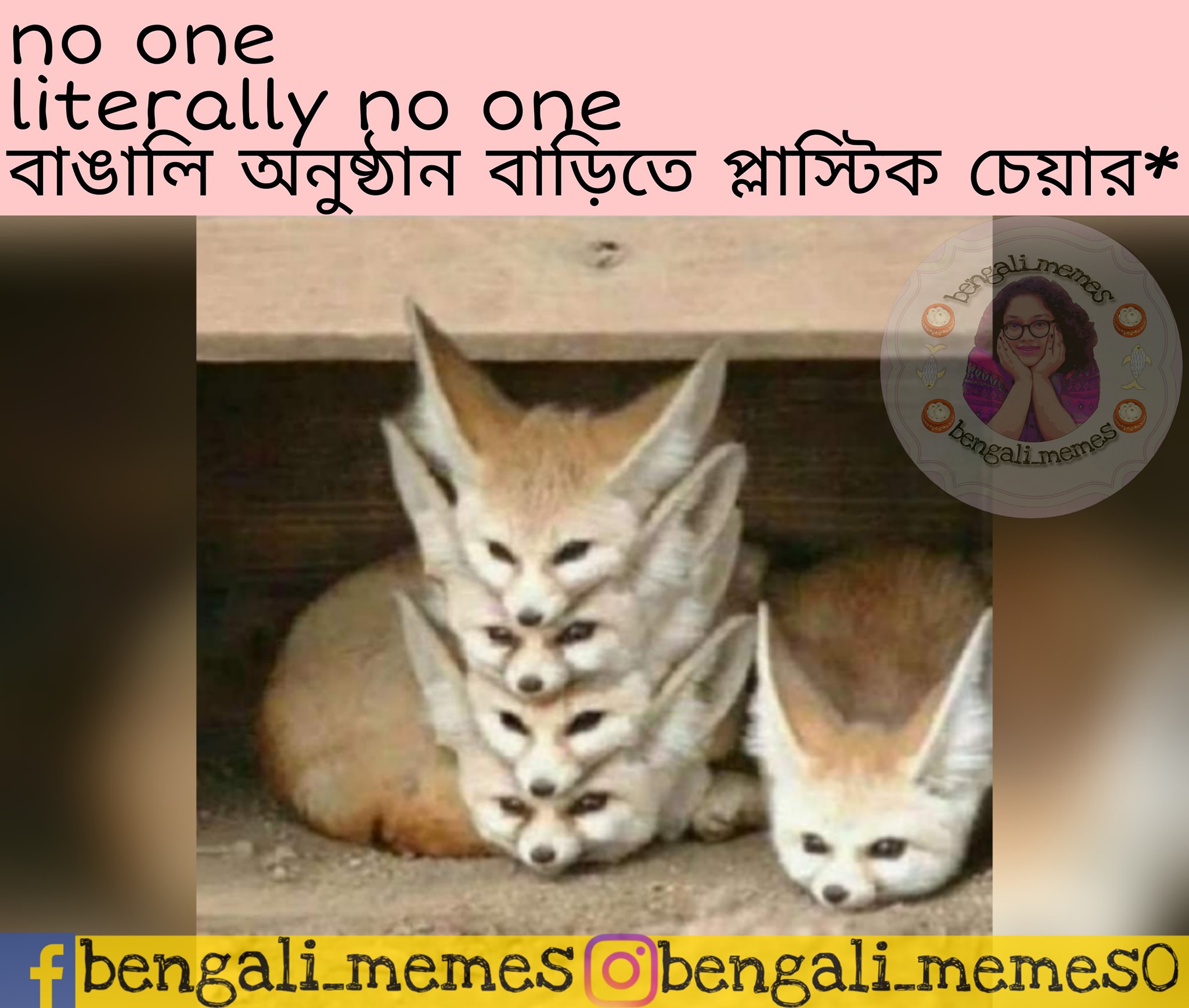}\\[2pt]
    \raggedright
    \textbf{(a)} \textbf{Text:} ``No one: / Literally no one: / Plastic chairs
    at a Bengali event house:''\\
    \textbf{Target:} Community\\
    \textbf{Mech.:} Comparative \& Stereotypical Ridicule
  \end{minipage}\hfill
  \begin{minipage}[t]{0.78\textwidth}
    \vspace{0pt}
    \begin{tabular}{@{}p{0.11\linewidth} p{0.75\linewidth} p{0.10\linewidth}@{}}
      \toprule
      \textbf{Gold} &
      The stacked foxes visually resemble plastic chairs piled together
      at Bengali event venues, humorously exaggerating a familiar
      social setting. & \\
      \midrule
      Qwen P0 &
      \ldots the seating provided was cheap plastic. This targets the
      Bengali community, \textcolor{red}{mocking their tendency to host lavish
      gatherings while cutting corners on basic amenities like furniture}.
      & \textcolor{red}{MEC, HAL} \\
      Qwen P3 &
      In Bengali households, chairs are stacked together before an
      event. The meme trolls this scenario with a picture of stacked foxes.
      & \textcolor{teal}{--} \\
      Gemma P0 &
      \ldots the animals' exaggeratedly large ears \ldots\ imply
      \textcolor{red}{that the Bengali community is characterized by having
      disproportionately large ears}.
      & \textcolor{red}{HAL} \\
      \bottomrule
    \end{tabular}
  \end{minipage}

  \vspace{6pt}
  \begin{minipage}[t]{0.20\textwidth}
    \vspace{0pt}\centering
    \includegraphics[width=\linewidth,height=3.4cm,keepaspectratio]{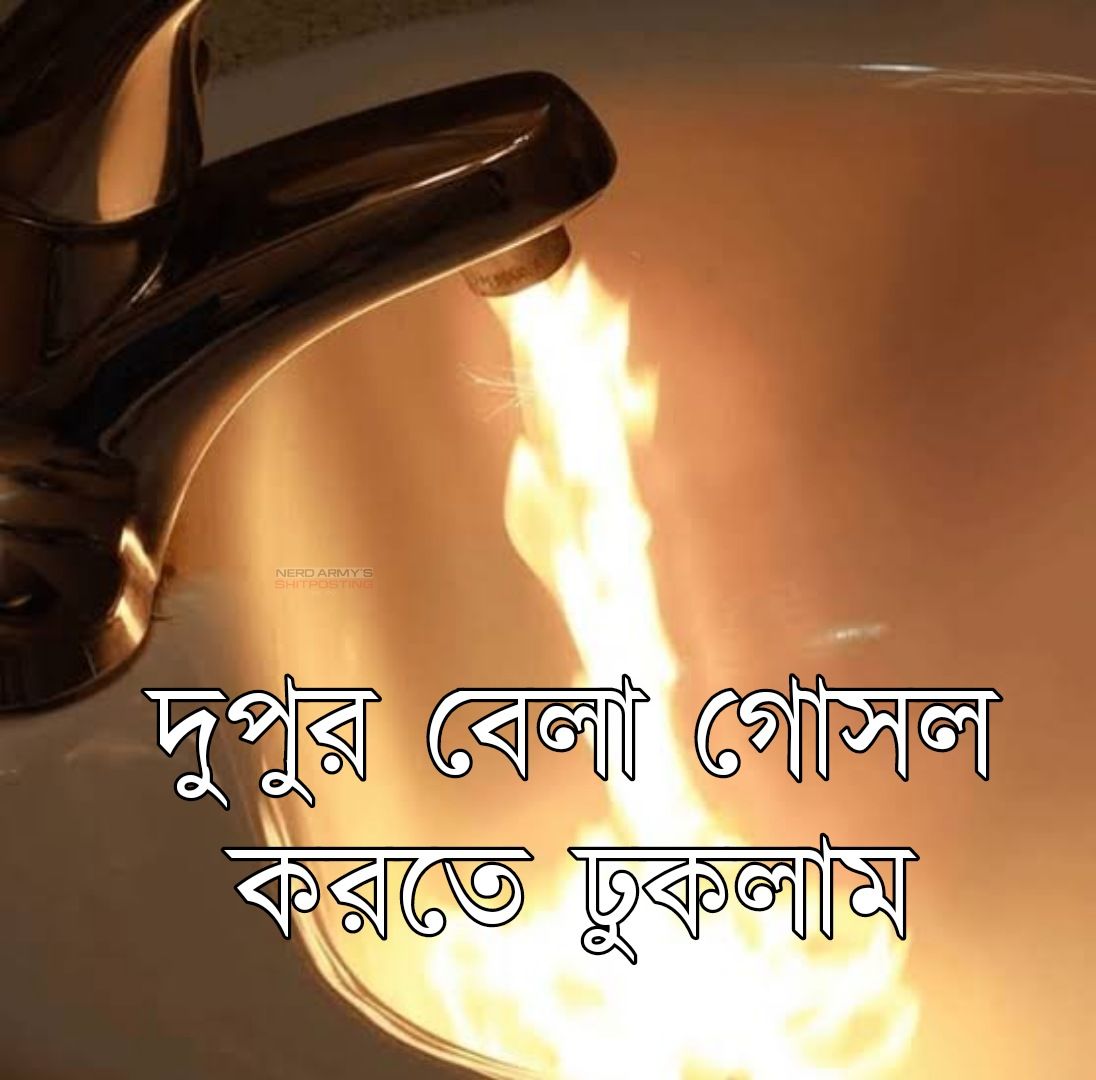}\\[2pt]
    \raggedright
    \textbf{(b)} \textbf{Text:} ``When I went to take a bath at noon''\\
    \textbf{Target:} Concept\\
    \textbf{Mech.:} Ironic \& Deceptive Framing
  \end{minipage}\hfill
  \begin{minipage}[t]{0.78\textwidth}
    \vspace{0pt}
    \begin{tabular}{@{}p{0.11\linewidth} p{0.75\linewidth} p{0.10\linewidth}@{}}
      \toprule
      \textbf{Gold} &
      Fire pours from the faucet instead of water, absurdly
      framing a bath on a hot summer afternoon as dangerous. & \\
      \midrule
      Qwen P0 &
      \ldots Bengali text that translates to \textcolor{red}{`I have no
      problem with you at noon'} \ldots\ This targets
      \textcolor{red}{individuals perceived as difficult, confrontational, or
      emotionally volatile}.
      & \textcolor{red}{BEN, TGT, MEC, HAL} \\
      Qwen P3 &
      A faucet emits fire instead of water, with the text `I went to
      take a bath at noon'. Juxtaposing this mundane action with the absurd
      visual, the meme uses ironic and deceptive framing to troll bathing
      on a summer afternoon.
      & \textcolor{teal}{--} \\
      \bottomrule
    \end{tabular}
  \end{minipage}

  \caption{Qualitative examples of explanations generated by 
  Qwen3.5-9B and Gemma3-4B under unconditioned ($P_0$) and 
  jointly conditioned ($P_3$) settings. Outputs are abbreviated, 
  with erroneous spans highlighted in red. Error codes follow 
  Table~\ref{tab:errors}. Example (b) was selected separately 
  from the hard-case samples used in the error analysis.}
  \label{fig:qualitative}
\end{figure*}

\paragraph{Unsupported contextual inference.}
Figure~\ref{fig:qualitative}(a) illustrates the distinction 
between target recognition and pragmatic interpretation. 
Under $P_0$, Qwen3.5-9B identifies the Bengali community 
but attributes unsupported financial motives to it. 
Gemma3-4B instead introduces an unsupported physical 
stereotype. Neither explanation captures the intended 
visual analogy between stacked foxes and plastic chairs. 
Under $P_3$, Qwen3.5-9B identifies the relevant objects 
and social context without introducing the earlier 
unsupported claims, although the visual analogy remains 
only partially articulated.

\paragraph{Misinterpretation of textual evidence.}
In Figure~\ref{fig:qualitative}(b), Qwen3.5-9B mistranslates 
the Bengali text under $P_0$, resulting in an interpretation 
inconsistent with the annotated target and mechanism. 
Its $P_3$ explanation correctly interprets the text and 
relates it to the visual depiction of a fire-emitting 
faucet. This example illustrates how misinterpreting 
textual evidence can lead to an incorrect account of 
the intended ridicule, even when the transcription 
is explicitly provided.

These cases illustrate distinct interpretation failures 
and heterogeneous responses to joint conditioning, 
without establishing the causal contribution of the 
supplied categories.

\section{Additional Discussion of Metrics}
\label{app:metric-discussion}

\paragraph{Contrasting responses to conditioning.}
Gemma3-4B receives low human ratings under 
$P_0$--$P_2$ (1.63--1.87) but improves to 3.01 under 
$P_3$. Despite its low human rating under $P_0$, 
its METEOR score is comparable to that of Qwen3VL-2B 
(0.221 vs.\ 0.220), whose human rating is substantially 
higher (3.19). Conversely, Qwen3VL-2B is the only model 
whose mean human rating decreases under joint 
conditioning (3.19 to 3.12), despite an increase in 
its LLM-judge rating (3.13 to 3.32). These contrasting 
patterns illustrate that improvements under conditioning 
are neither uniform across models nor consistently 
reflected by different evaluation methods.

\paragraph{Disagreement across evaluation metrics.}
Reference-based metrics exhibit distinct model preferences 
(Table~\ref{tab:explanation_eval}). While Qwen3.5-9B 
leads in METEOR and SBERT similarity, Pixtral-12B 
and InternVL3.5-8B achieve the highest ROUGE-L and 
BERTScore, respectively. BERTScore assigns relatively 
high scores to the InternVL models (0.210--0.252). 
Under $P_0$, InternVL3.5-8B substantially outperforms 
LLaMA-3-LLaVA-NeXT-8B in BERTScore (0.231 vs.\ 0.067), 
despite their comparable human ratings (3.37 vs.\ 3.35). 
These model-level discrepancies complement the aggregate 
correlation analysis (\S\ref{sec:results-metric-agreement}), 
illustrating that similarity to a reference explanation 
can diverge from human-assessed pragmatic interpretation 
quality.

\section{Error Taxonomy}
\label{app:errors}

We characterize explanation failures using eight 
non-exclusive error categories. An explanation may receive 
multiple error codes when distinct failures co-occur, 
or remain unmarked when no predefined error is identified. 
The categories used in Section~\ref{sec:analysis} are 
defined below.

\noindent\textbf{Ignored Text (TXT):} Fails to incorporate 
relevant information from the supplied Bengali text, 
interpreting the meme primarily from its visual content.

\noindent\textbf{Literal Interpretation (LIT):} Interprets 
the meme at the literal level while overlooking its 
intended irony, sarcasm, figurative meaning, or implied 
ridicule.

\noindent\textbf{Target Error (TGT):} Identifies an 
incorrect or insufficiently specific target of ridicule. 
Under $P_3$, this includes incorrectly applying or 
contradicting the supplied target category.

\noindent\textbf{Mechanism Error (MEC):} Misidentifies 
the dominant trolling mechanism or incorrectly explains 
how it operates in the meme. Under $P_3$, this includes 
incorrectly applying or contradicting the supplied 
mechanism category.

\noindent\textbf{Hallucination (HAL):} Introduces facts, 
motives, events, or contextual claims unsupported by 
the meme or verified contextual information.

\noindent\textbf{Cultural Reference Error (CUL):} Fails 
to recognize or correctly interpret a cultural, political, 
religious, or sports reference relevant to the intended 
meaning.

\noindent\textbf{Bengali Interpretation Error (BEN):} 
Misinterprets the supplied Bengali text through incorrect 
translation or misunderstanding of idioms, colloquial 
expressions, slang, or wordplay.

\noindent\textbf{Label Parroting (PAR):} States or repeats 
a predicted or supplied target or mechanism label without 
explaining its relationship to the meme's content.

Two annotators independently identified explanation 
failures, with disagreements resolved through adjudication 
by the supervising expert. The error categories describe 
observable properties of generated explanations rather 
than the internal processes responsible for them.

\section{Implementation Details}
\label{app:implementation}

\paragraph{Input.}
Each model receives the meme image and a 
configuration-specific prompt containing the manually 
transcribed Bengali text. Providing the transcription 
reduces dependence on OCR while retaining the need to 
interpret textual and visual evidence jointly. Images 
are resized to a maximum dimension of 768 pixels, 
preserving their aspect ratio.

\paragraph{Decoding.}
We employ greedy decoding with a repetition penalty 
of 1.05 and a maximum generation length of 320 tokens. 
Models generate structured JSON outputs containing 
the required categorical predictions and explanation, 
with generation terminating upon completion of the 
JSON object or reaching the token limit. Reasoning 
(``thinking'') modes are disabled where supported. 
Decoding parameters remain fixed across models and 
diagnostic configurations. The supplied categorical 
information and required outputs vary according to 
Section~\ref{sec:conditioning}.

\paragraph{Computational setup.}
All models are evaluated in FP16 precision using the 
Hugging Face \texttt{transformers} library on Kaggle 
with two NVIDIA T4 GPUs (16\,GB each) and model 
sharding. The random seed is fixed to 42. Evaluating 
one model under a single diagnostic configuration 
requires approximately 7--8 hours.

\section{Classification Results}
\label{app:classification}

We report class-wise F1-scores for target and mechanism 
identification, complementing the macro-F1 results in 
Section~\ref{sec:results-classification}. Target 
identification is evaluated under $P_0$ and $P_2$, 
while mechanism identification is evaluated under 
$P_0$ and $P_1$. Neither classification task is 
performed under $P_3$, where both gold categories 
are supplied.

\begin{table*}[t]
\centering
\scriptsize
\setlength{\tabcolsep}{3pt}
\caption{Class-wise F1-scores for target and
trolling-mechanism identification. Target identification
is evaluated without gold-label conditioning ($P_0$)
and with the gold mechanism ($P_2$), while mechanism
identification is evaluated without conditioning
($P_0$) and with the gold target ($P_1$).
The highest F1-score for each category across models
and configurations is in \textbf{bold}.}
\label{tab:classwise_f1_results}

\begin{tabular}{l cc cc cc cc cc cc cc cc}
\toprule
& \multicolumn{8}{c}{\textbf{Target Identification}} &
\multicolumn{8}{c}{\textbf{Trolling Mechanism Identification}} \\
\cmidrule(lr){2-9}
\cmidrule(lr){10-17}
& \multicolumn{2}{c}{\textbf{IND}}
& \multicolumn{2}{c}{\textbf{ORG}}
& \multicolumn{2}{c}{\textbf{COM}}
& \multicolumn{2}{c}{\textbf{CON}}
& \multicolumn{2}{c}{\textbf{DRD}}
& \multicolumn{2}{c}{\textbf{IDF}}
& \multicolumn{2}{c}{\textbf{CSR}}
& \multicolumn{2}{c}{\textbf{PBT}} \\
\cmidrule(lr){2-3}
\cmidrule(lr){4-5}
\cmidrule(lr){6-7}
\cmidrule(lr){8-9}
\cmidrule(lr){10-11}
\cmidrule(lr){12-13}
\cmidrule(lr){14-15}
\cmidrule(lr){16-17}
\textbf{Model}
& $P_0$ & $P_2$
& $P_0$ & $P_2$
& $P_0$ & $P_2$
& $P_0$ & $P_2$
& $P_0$ & $P_1$
& $P_0$ & $P_1$
& $P_0$ & $P_1$
& $P_0$ & $P_1$ \\
\midrule

Qwen3.5-9B
& 0.536 & 0.607
& 0.286 & 0.308
& 0.419 & \textbf{0.428}
& 0.327 & 0.337
& 0.321 & 0.514
& 0.419 & \textbf{0.430}
& 0.354 & 0.391
& 0.087 & \textbf{0.142} \\

Pixtral-12B
& 0.584 & 0.590
& 0.154 & \textbf{0.383}
& 0.378 & 0.393
& 0.344 & 0.345
& 0.332 & \textbf{0.585}
& 0.377 & 0.420
& 0.180 & 0.248
& 0.047 & 0.132 \\

InternVL3.5-8B
& 0.678 & \textbf{0.692}
& 0.306 & 0.348
& 0.350 & 0.373
& 0.214 & 0.282
& 0.368 & 0.434
& 0.365 & 0.411
& 0.351 & \textbf{0.394}
& 0.017 & 0.033 \\

LLaMA-3-LLaVA-NeXT-8B
& 0.412 & 0.419
& 0.227 & 0.286
& 0.227 & 0.310
& 0.367 & \textbf{0.377}
& 0.221 & 0.254
& 0.368 & 0.381
& 0.346 & 0.361
& 0.088 & 0.117 \\

Qwen3VL-4B
& 0.351 & 0.505
& 0.156 & 0.203
& 0.256 & 0.322
& 0.192 & 0.224
& 0.122 & 0.271
& 0.175 & 0.336
& 0.080 & 0.328
& 0.015 & 0.093 \\

Qwen3VL-2B
& 0.340 & 0.467
& 0.133 & 0.146
& 0.246 & 0.282
& 0.182 & 0.185
& 0.110 & 0.232
& 0.166 & 0.301
& 0.071 & 0.283
& 0.014 & 0.071 \\

InternVL3.5-4B
& 0.327 & 0.430
& 0.097 & 0.136
& 0.240 & 0.251
& 0.147 & 0.172
& 0.098 & 0.204
& 0.157 & 0.264
& 0.061 & 0.244
& 0.013 & 0.058 \\

Gemma3-4B
& 0.315 & 0.387
& 0.057 & 0.126
& 0.217 & 0.226
& 0.119 & 0.162
& 0.084 & 0.174
& 0.148 & 0.226
& 0.052 & 0.201
& 0.012 & 0.040 \\

PaliGemma2-3B
& 0.303 & 0.346
& 0.053 & 0.116
& 0.182 & 0.216
& 0.090 & 0.151
& 0.071 & 0.145
& 0.140 & 0.188
& 0.042 & 0.163
& 0.011 & 0.024 \\

SmolVLM2-2.2B
& 0.290 & 0.297
& 0.000 & 0.106
& 0.147 & 0.206
& 0.063 & 0.141
& 0.056 & 0.115
& 0.136 & 0.151
& 0.031 & 0.115
& 0.000 & 0.014 \\

\bottomrule
\end{tabular}
\end{table*}

\subsection{Class-wise Analysis}
\label{sec:classwise-analysis}

\paragraph{Target identification.}
Individual (IND) consistently achieves higher F1-scores 
than the other target categories across models and 
configurations, reaching 0.692 with InternVL3.5-8B 
under $P_2$. The highest scores for Organization 
(ORG), Community (COM), and Concept (CON) are 
0.383, 0.428, and 0.377, respectively. These differences 
should be interpreted in light of the imbalanced category 
distributions, particularly the limited representation 
of ORG (25 instances).

Mechanism conditioning ($P_2$) improves class-wise 
F1-scores for all models and target categories relative 
to $P_0$, although the magnitude varies considerably. 
For example, Qwen3VL-4B improves from 0.351 to 0.505 
on IND, while Pixtral-12B improves from 0.154 to 
0.383 on ORG. Nevertheless, substantial differences 
between target categories persist under conditioning.

\paragraph{Trolling-mechanism identification.}
The highest F1-scores for Direct Derision (DRD), 
Ironic \& Deceptive Framing (IDF), and Comparative 
\& Stereotypical Ridicule (CSR) are 0.585, 0.430, 
and 0.394, respectively. Provocative Baiting (PBT) 
consistently achieves the lowest F1-score across 
all models and configurations, with a maximum of 
0.142.

Target conditioning ($P_1$) improves class-wise 
F1-scores across all models and mechanism categories. 
Notable improvements include DRD for Pixtral-12B 
(0.332 to 0.585) and CSR for Qwen3VL-4B 
(0.080 to 0.328). However, PBT remains poorly 
recognized, with F1-scores ranging from 0.014 to 
0.142 under $P_1$. Thus, improved access to target 
information does not resolve difficulties in 
distinguishing all communicative mechanisms.

\subsection{Classification Error Analysis}
\label{sec:error-analysis}

\begin{figure*}[t]
    \centering
    \begin{subfigure}[b]{0.48\linewidth}
        \centering
        \includegraphics[width=\linewidth]{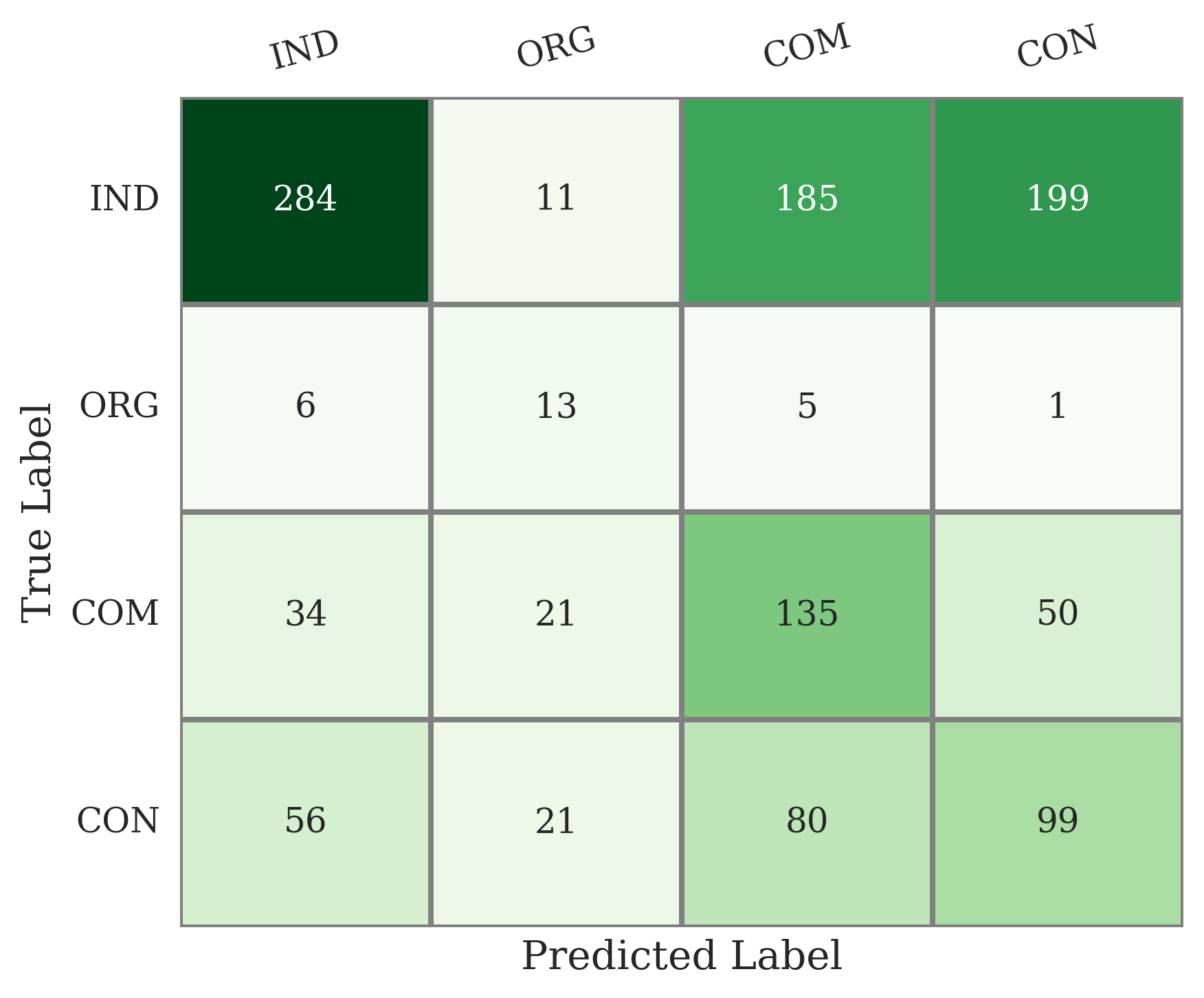}
        \caption{Target identification}
        \label{fig:target_cm}
    \end{subfigure}
    \hfill
    \begin{subfigure}[b]{0.48\linewidth}
        \centering
        \includegraphics[width=\linewidth]{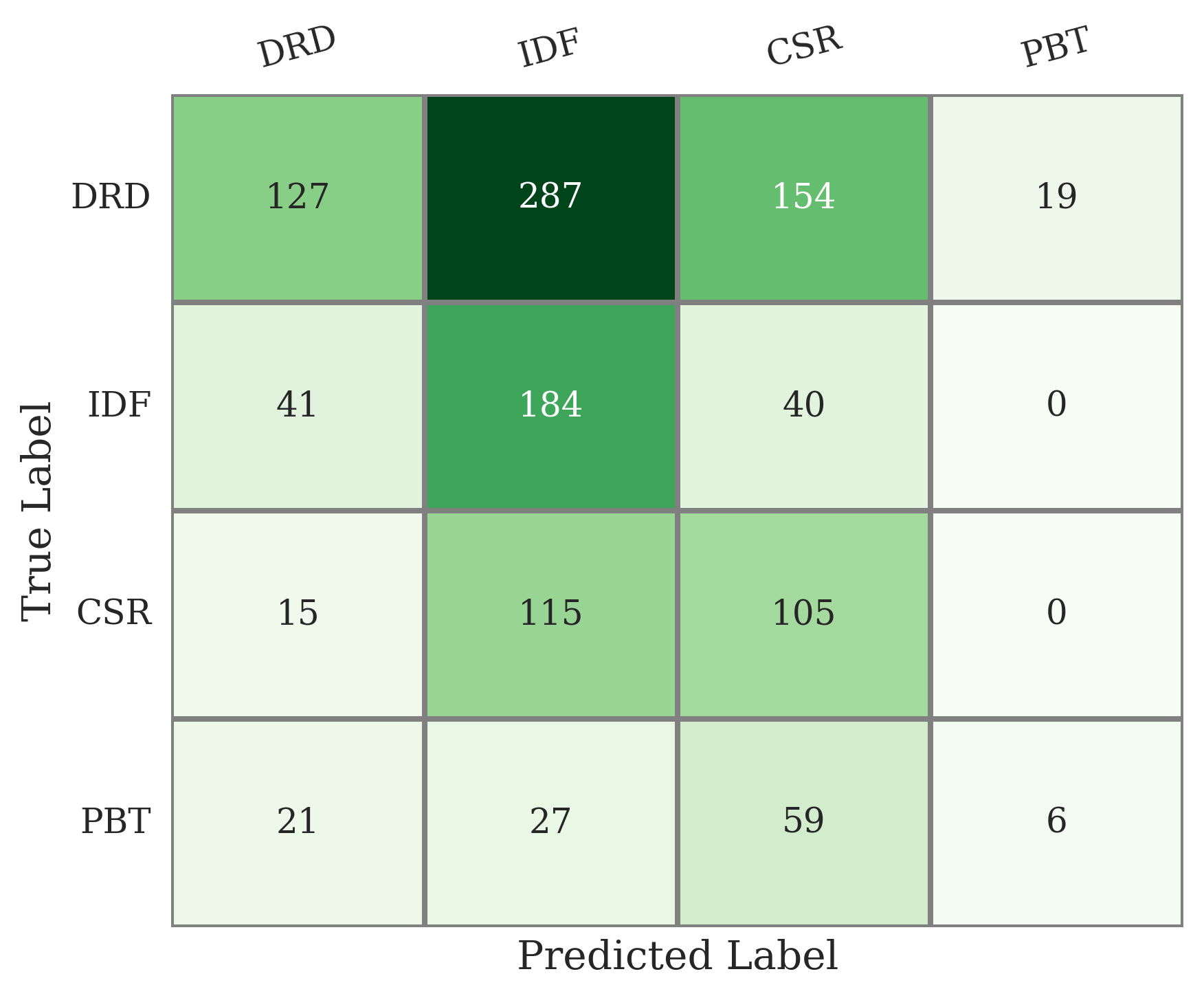}
        \caption{Trolling-mechanism identification}
        \label{fig:mechanism_cm}
    \end{subfigure}
    \caption{Confusion matrices of Qwen3.5-9B under 
    $P_0$ for target and trolling-mechanism 
    identification. Rows represent gold categories 
    and columns represent predicted categories.}
    \label{fig:overall_cm}
\end{figure*}

Figure~\ref{fig:overall_cm} presents the confusion 
matrices of Qwen3.5-9B under $P_0$. We examine 
category-level prediction errors to characterize 
difficulties in recognizing communicative components. 
These observations are specific to the analyzed model.

\paragraph{Confusion among target categories.}
Qwen3.5-9B correctly identifies 284 of 679 IND 
instances (41.8\% recall), while frequently assigning 
them to COM (185) or CON (199). Among CON instances, 
99 of 256 are correctly identified (38.7\% recall), 
with 80 classified as COM and 56 as IND. COM achieves 
56.3\% recall (135 of 240), with 50 instances 
classified as CON. ORG achieves 52.0\% recall 
(13 of 25), although its limited support restricts 
category-specific conclusions.

These patterns reveal substantial confusion between 
individual, collective, and conceptual targets, 
indicating difficulties in determining the scope 
of intended ridicule.

\paragraph{Confusion among trolling mechanisms.}
For DRD, Qwen3.5-9B correctly identifies 127 of 
587 instances (21.6\% recall), while assigning 
287 to IDF and 154 to CSR. In contrast, IDF achieves 
69.4\% recall (184 of 265), with 40 instances 
classified as CSR and 41 as DRD. This asymmetry 
indicates a tendency to assign indirect or comparative 
mechanisms to memes annotated as direct derision.

\paragraph{Difficulty identifying Provocative Baiting.}
PBT achieves the lowest mechanism recall, with only
6 of 113 instances correctly identified (5.3\%).
The remaining instances are classified as CSR (59),
IDF (27), or DRD (21). This pattern is consistent
with the low class-wise F1-scores observed across
models.

Overall, the confusion patterns reveal difficulties
in distinguishing target scope and dominant trolling
mechanisms. However, classification errors alone
cannot establish whether these difficulties arise
from contextual ambiguity, insufficient cultural
knowledge, or inadequate integration of multimodal
evidence.

\section{Prompt Design}
\label{app:prompts}

\subsection{Generation and Classification Tasks}

The four diagnostic configurations ($P_0$--$P_3$) 
share identical explanation instructions but differ 
in the categorical information supplied and the 
classification outputs required. Under $P_0$, models 
predict both the target and trolling mechanism. 
Under $P_1$ and $P_2$, the gold target and mechanism 
categories, respectively, are supplied alongside 
their definitions, and the corresponding classification 
task is omitted. Under $P_3$, both gold categories 
and their definitions are supplied, and only an 
explanation is requested. The following reproduces 
the prompt used under $P_0$.

\begin{miniprompt}[Prompt for $P_0$]
You are an expert analyst of Bengali social-media troll memes.
You are given a Bengali troll meme along with its extracted text. Read the given Bengali text and inspect its visual content carefully. Combining both visual and textual information, do the following tasks: \\

Task 1 - Explanation: write a concise, self-contained explanation in English (3-5 sentences). Describe the relevant Bengali text and visual cues, the implied meaning, who or what is targeted, and how the meme ridicules, humiliates, deceptively frames, stereotypes, or provokes the target. Do not invent background facts that are not supported by the meme. \\

Task 2 - Target category: choose exactly ONE of the following labels. Individual / Organization / Community / Concept \\

Task 3 - Primary trolling mechanism: choose exactly ONE of the following labels. Direct Derision / Ironic \& Deceptive Framing / Comparative \& Stereotypical Ridicule / Provocative Baiting \\

Return ONLY one valid JSON object, with no markdown and no text before or after it, in exactly this format:

\texttt{\{"explanation": "<your explanation>",}
\texttt{"target\_category": "<one of the four labels>",}
\texttt{"trolling\_mechanism": "<one of the four labels>"\}}
\end{miniprompt}

The remaining configurations modify the supplied 
categorical information, classification instructions, 
and corresponding JSON fields while retaining the 
explanation instructions.

\subsection{LLM-as-a-Judge Prompt}

Gemini 3 Flash evaluates generated explanations using 
the meme image, its transcribed Bengali text, the 
human-written reference explanation, and the candidate 
explanation. Adapted from visual question-answering 
evaluation, the prompt requests a single holistic 
rating rather than separate dimension-specific scores. 
The evaluation instructions are reproduced below.

\begin{miniprompt}[Prompt for Explanation Evaluation]
You are an expert social media analyst tasked with evaluating the soundness of candidate answers for cultural visual question-answering. \\

You are given: 1. An image, 2. The text extracted from the image, 3. A human-written reference explanation, and 4. A VLM-generated candidate explanation. \\

Your task is to evaluate how good the VLM-generated candidate explanation is compared to the human-written reference explanation in terms of factual consistency, explanation correctness, and fluency.\\

Scoring:
Give the explanation an overall score from 1 to 5. \\
1 = very poor \\
2 = poor \\
3 = acceptable \\
4 = good \\
5 = excellent \\

Return only the overall score.
\end{miniprompt}

\end{document}